\documentclass[11pt]{article}
\usepackage{knowcomp-report}

\newcommand{\bench}{\textsc{OntologyBench}}
\newcommand{\Codex}{Codex}              
\newcommand{\ClaudeCode}{Claude Code}   
\newcommand{\OGDA}{OGDA}
\newcommand{\AO}{Auto Ontology}
\newcommand{\none}{\texttt{none}}
\newcommand{\gold}{\texttt{gold}}
\newcommand{\pred}{\texttt{self}}

\newcommand{\Tone}{\textbf{T1}}
\newcommand{\Ttwo}{\textbf{T2}}
\newcommand{\Tthree}{\textbf{T3}}
\definecolor{deltaUp}{HTML}{1B7F5C}
\definecolor{deltaDown}{HTML}{B91C1C}
\definecolor{deltaZero}{HTML}{64748B}
\newcommand{\dup}[1]{{\scriptsize\textcolor{deltaUp}{(#1)}}}
\newcommand{\ddn}[1]{{\scriptsize\textcolor{deltaDown}{(#1)}}}
\newcommand{\dzr}[1]{{\scriptsize\textcolor{deltaZero}{(#1)}}}

\reporttitle{OntologyBench: Benchmarking How Agents Construct, Utilize, and Refine Ontologies for Enterprise Data}
\reportshorttitle{OntologyBench: Benchmarking How Agents Construct, Utilize, and Refine Ontologies for Enterprise Data}
\reportauthors{Yisen Gao$^{1}$, Boyi Zhang$^{1}$, Hong Ting Tsang$^{1}$, Runyu Zhou$^{1}$, Qiqi Wu$^{1}$,\\
Lijinfen Wan$^{1}$, Qidi Kong$^{1}$, Minho Joh$^{1}$, Jinyu Wu$^{1}$, Jiawei Zhou$^{1}$, Haoyu Huang$^{1}$,\\
Zhongwei Xie$^{1}$, Yufei Li$^{1}$, Qiao Xiao$^{1}$, Jiaxin Bai$^{2}$, Yangqiu Song$^{1}$}
\reportaffil{$^{1}$Department of Computer Science and Engineering, The Hong Kong University of Science and Technology\\
$^{2}$Department of Computer Science, Hong Kong Baptist University}
\reportemail{\texttt{ygaodi@connect.ust.hk}}
\reportdate{}
\reportlinks{\textbf{Code:} \href{https://github.com/HKUST-KnowComp/OntologyBench}{\texttt{https://github.com/HKUST-KnowComp/OntologyBench}}\\
\textbf{Data:} \href{https://huggingface.co/datasets/Eason-nuo/OntologyBench}{\texttt{https://huggingface.co/datasets/Eason-nuo/OntologyBench}}}

\begin{document}
\makereporttitle

\begin{reportabstract}
Enterprise data agents increasingly rely on an \emph{ontology} (a structured semantic layer specifying physical schemas, column mappings, and domain concepts) to reason over heterogeneous enterprise data. Although recent work proposes constructing such ontologies automatically with large language models (LLMs), no benchmark evaluates built ontologies against data-verified ground truth or measures whether they genuinely improve downstream analytics. We introduce \bench{}, a benchmark of 109 enterprise data units drawn from four public sources (Power BI projects, SQLite databases, relational databases, and multi-domain data lakes), each paired with a human-verified, executable gold ontology in the three-layer Apache Ossie format. \bench{} evaluates a closed loop of three tasks: constructing an ontology from raw data (\Tone{}), utilizing an ontology to answer 311 audited analytical questions (\Ttwo{}), and refining a built ontology from downstream execution failures (\Tthree{}). Across 1{,}308 construction runs, 9{,}641 downstream attempts, and nine repair configurations spanning four harnesses and four LLMs, we establish four main findings. First, human-verified gold ontologies consistently improve every downstream solver by 8.2 to 13.2 points over raw data at negligible compute overhead. Second, automatically built ontologies reach an objective score of at most 0.59 (0.64 subjectively), yield no statistically significant downstream gain, and actively cause negative transfer when physical quality or join precision is low, accounting for over one-third of the gap to gold. Third, general-purpose coding agents outperform dedicated ontology builders across all configurations because they flexibly write code to parse raw files, verify data invariants, and iteratively self-check their outputs, whereas dedicated builders remain far less flexible in parsing and verification. Fourth, in \Tthree{}, even with unlimited repair time, solver reasoning notes, and leakage-free reference feedback, structural improvements remain modest and largely localized to seen units: agents reliably recover failed training questions, yet achieve zero significant generalization on held-out questions and still trail gold by a wide margin. Together, these results pinpoint verifiable physical grounding, business semantics, and cross-unit generalization as the core bottlenecks of automated enterprise ontology engineering.

\end{reportabstract}

\vspace{4pt}
\noindent{\small\textbf{\color{kcNavy}Keywords:} Ontology Construction, Semantic Layer, Enterprise Data Agents, Ontology Refinement, Benchmark}

\vspace{6pt}

\section{Introduction}
\label{sec:intro}

Large language model (LLM) agents have progressed rapidly from single-turn question answering to tool-augmented workflows and multi-step deep research~\citep{sing,xu2025comprehensive,zhang2025deep,gao2026toward}. Beyond general-purpose assistance, they are increasingly deployed in real enterprise production environments~\citep{eledger}, where dedicated data and enterprise agents~\citep{dsstar,ogda} write code and SQL queries to solve analytical problems over internal data. Yet enterprise data is rarely clean or well-structured: it often lives in heterogeneous data lakes comprising hundreds or thousands of database tables, Power BI exports, multi-sheet spreadsheets, and raw files that far exceed any model's context window. Even when an agent can write valid SQL or Python, critical semantics are missing from the raw schema: the columns required to answer a question are often split across heterogeneously formatted tables under mismatched names, with no explicit specification of how they join or what their codes and metrics mean. Left to discover, parse, and join these sprawling repositories from scratch on every query, raw data agents still fall short.

To make agents effective in enterprise settings, \emph{ontologies} (often referred to as \emph{semantic layers} in industry) have attracted growing attention as a bridge between complex enterprise data and analytical agents~\citep{ossie,autoschemakg}. Following industrial standards such as Palantir Foundry and Open Semantic Interchange (OSI, Apache Ossie)~\citep{ossie}, an ontology is an explicit, machine-readable specification composed of three layers: a \emph{semantic layer} (S) that specifies how raw sources are parsed, which keys and grains are unique, how tables join and with what cardinality, and what units, codes, and sentinel values mean; a \emph{mapping layer} (M) that binds physical columns to business roles and conditional interpretations; and an \emph{ontology layer} (O) that defines entity concepts, relationships, inheritance hierarchies, and domain constraints. Early deployments relied on human analysts to author and maintain this artifact before exposing it to agents. As agentic automation has matured, however, the field has moved decisively toward automating the entire lifecycle: letting LLMs construct, utilize, and refine ontologies directly from raw data~\citep{autoontology,ogda,evoontology}.

This shift exposes a blind spot between two rapidly growing lines of work. On one side, ontology-grounded agents~\citep{ograg,agentonto} assume that an accurate, authoritative ontology is already given before querying. On the other side, automated ontology construction systems~\citep{autoontology,ogda,evoontology} induce schemas directly from raw tables, yet validate them mainly through internal graph heuristics or self-contained downstream tasks. Whether an automatically constructed, imperfect ontology genuinely helps a capable downstream agent, or instead misleads an agent that would otherwise answer correctly, has never been systematically tested. This raises three linked questions across the lifecycle:
\begin{itemize}
  \item \textbf{Q1 (Construct):} Can agents construct accurate ontologies directly from raw enterprise data?
  \item \textbf{Q2 (Utilize):} Can agents utilize an ontology to improve downstream performance, or do noisy, partially correct ontologies cause negative transfer?
  \item \textbf{Q3 (Refine):} Can agents refine a defective ontology based on downstream execution failures so that the improvement generalizes to unseen questions?
\end{itemize}

Existing benchmarks cannot answer these questions because they lack verified ground truth on both the ontology and the downstream side. Data-agent benchmarks~\citep{dacomp,kramabench,bibench,fdabench,spider2}  supply raw files and analytical questions, yet provide no reference ontology, and even their own reference answers contain substantial errors that obscure solver failures. Without data-verified gold ontologies, ontology quality itself cannot be measured rigorously: relational database benchmarks supply foreign key graphs without business or parse semantics~\citep{relbench}, while ontology learning and knowledge graph construction benchmarks evaluate schema induction from text rather than declarations executable against tables~\citep{babaei2023llms4ol,autoschemakg}. Moreover, existing system evaluations couple ontology construction with downstream answering on their own tasks, lack leakage controls, and evaluate descriptions only on matched items (which hides omitted entities and mappings), making it impossible to separate ontology quality from solver skill or isolate negative transfer.

\paragraph{\bench{}} We introduce \bench{}, the first benchmark that evaluates the full \emph{construct, utilize, and refine ontology} loop over heterogeneous enterprise data with data-verified gold ontology. \bench{} spans 109 data units (2{,}748 raw files) drawn from four public sources ranging from clean relational schemas to raw data lakes: BI-Bench~\citep{bibench}, FDABench~\citep{fdabench}, RelBench~\citep{relbench}, and KramaBench~\citep{kramabench}, covering enterprise, scientific, biomedical, and public-sector domains. For every unit, we construct a three-layer Apache Ossie gold ontology~\citep{ossie} extended with executable data-level semantics via AI pre-annotation, targeted review across seven human annotator groups, and exhaustive verification against raw data, while auditing and repairing defective downstream reference answers. We evaluate two dedicated ontology builders (\OGDA{} and \AO{}) and two general-purpose coding agents (\Codex{} and \ClaudeCode{}) across four LLMs (GPT-6.1-sol, Claude Opus 5.5, DeepSeek-V4.1-Flash, and GLM-5.3-Flash) over all three tasks.

\begin{figure}[t]
\centering
\includegraphics[width=\textwidth]{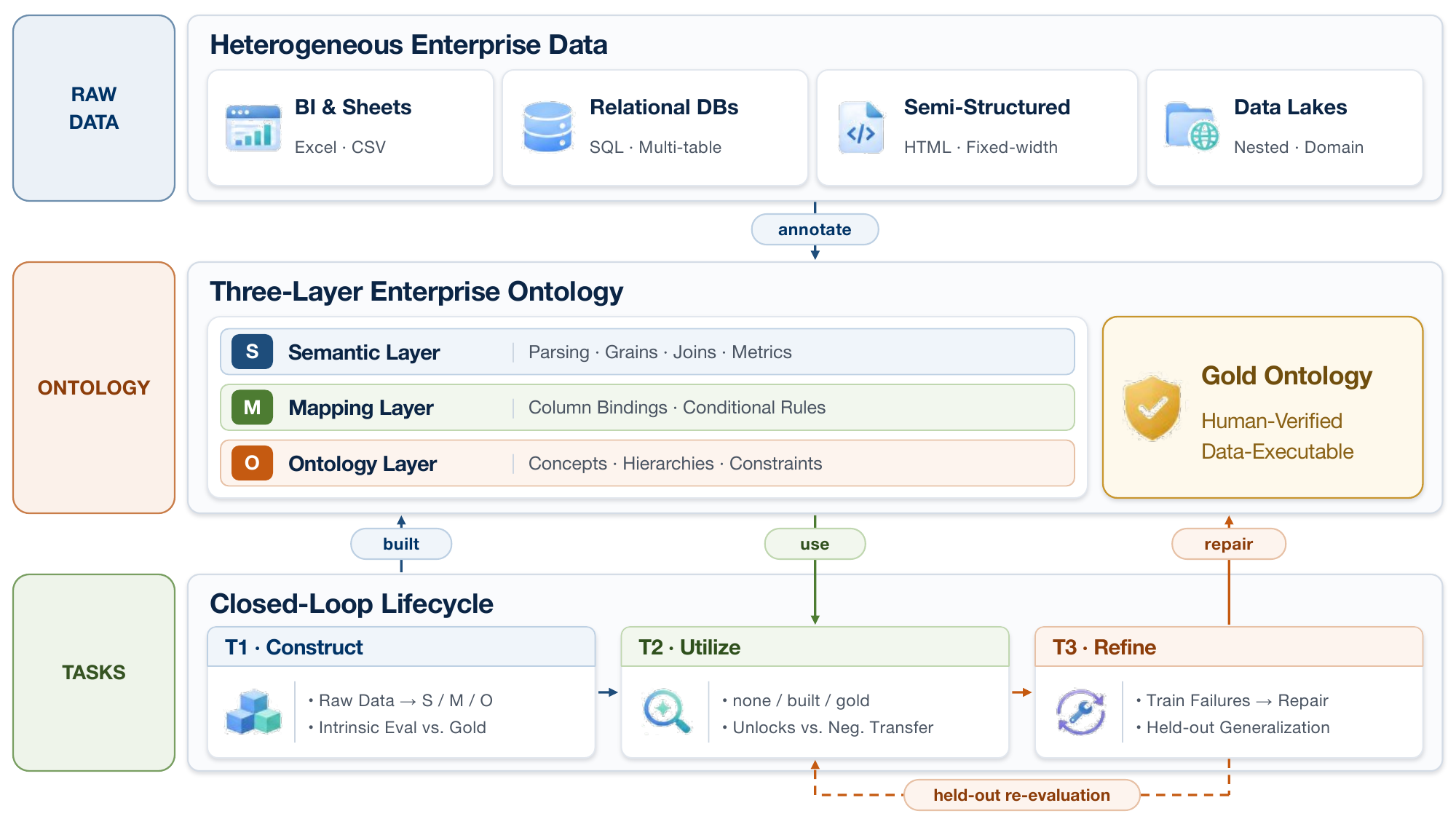}
\caption{Overview of \bench{}. Top: heterogeneous enterprise data repositories across four sources. Middle: the three-layer Apache Ossie ontology (S, M, O) with data-verified gold references. Bottom: closed-loop evaluation across \Tone{} (Construct), \Ttwo{} (Utilize), and \Tthree{} (Refine).}
\label{fig:overview}
\end{figure}

\bench{} operationalizes these three questions into a closed-loop evaluation (Figure~\ref{fig:overview}):
\begin{itemize}
  \item \textbf{\Tone{} Construct.} Given raw data with schema ground truth masked, build a three-layer ontology from scratch, evaluated against gold with eleven objective metrics and a coverage-aware LLM judge.
  \item \textbf{\Ttwo{} Utilize.} Given no ontology, the gold ontology, or a \Tone{}-built ontology, answer 311 downstream analytical questions to test whether agents effectively exploit ontologies and when imperfect ones hurt performance.
  \item \textbf{\Tthree{} Refine.} Given its \Tone{} ontology and downstream execution failures on a training split, refine the ontology and evaluate whether structural quality and downstream accuracy improve on held-out questions.
\end{itemize}

\paragraph{Findings} Our evaluation reveals a sharp divide between human-verified and automatically built ontologies:
\begin{enumerate}
  \item \textbf{Verified ontologies consistently help every solver.} Providing the gold ontology yields consistent, statistically significant gains ($+8.2$ to $+13.2$ points) across every tested solver and data source at negligible compute overhead.
  \item \textbf{Automatically built ontologies fall short and can actively mislead.} Even the strongest builders leave substantial headroom and yield no statistically significant downstream improvement over raw data; imprecise ontologies actively cause negative transfer, overriding correct solver priors.
  \item \textbf{Coding agents outperform dedicated builders through flexible parsing and self-checking.} General-purpose coding agents consistently outrank dedicated builders on both objective and subjective evaluations because they flexibly write code to parse heterogeneous files, probe data invariants, and iteratively self-check their outputs, whereas dedicated builders lack this flexibility and omit key semantic constructs.
  \item \textbf{Feedback-driven repair remains localized and rarely generalizes.} Even with unlimited repair time, solver reasoning notes, and leakage-free reference feedback, structural improvements concentrate on seen units and reliably recover training failures, yet fail to generalize significantly on held-out same-unit or cross-unit questions and remain well below gold.
\end{enumerate}

\section{Related Work}
\label{sec:related}

\paragraph{From schema discovery to automated ontology construction} Classical data management studies discover joinable columns and match schemas across data lakes~\citep{koutras2021valentine,fan2022semantics}, while recent relational benchmarks and graph methods infer primary and foreign keys over multi-table schemas~\citep{relbench,ngdbench}. Moving beyond physical keys toward richer business semantics, industrial semantic-layer standards such as Apache Ossie (Open Semantic Interchange)~\citep{ossie} organize enterprise knowledge into vendor-neutral semantic, mapping, and ontology layers. Building on LLMs, recent benchmarks and systems automate ontology learning, construction, and evolution: LLMs4OL evaluates ontology typing and taxonomy extraction from text~\citep{babaei2023llms4ol}; AutoSchemaKG induces schemas from web-scale text~\citep{autoschemakg}; NVIDIA Auto Ontology compiles enterprise ontologies from databases to ground agent queries~\citep{autoontology}; OGDA constructs ontologies via a proposer-verifier loop with data-level hypothesis tests~\citep{ogda}; and EvoOntology maintains a self-evolving ontology layer~\citep{evoontology}. However, prior work either stops at isolated foreign keys or text-induced graphs, or evaluates end-to-end systems on self-contained tasks without a shared, data-verified ground truth. \bench{} adopts Apache Ossie unchanged as its base format and unifies evaluation across heterogeneous enterprise lakes, covering parse rules, composite and non-equi joins, directional cardinalities, minimal grains, and business semantics.

\paragraph{Data agents and benchmarks} On the downstream side, text-to-SQL benchmarks such as BIRD~\citep{bird} and Spider 2.0~\citep{spider2} evaluate query generation over known schemas, while heterogeneous data-agent benchmarks and systems such as DS-STAR~\citep{dsstar}, BI-Bench~\citep{bibench}, FDABench~\citep{fdabench}, DACOMP~\citep{dacomp} and KramaBench~\citep{kramabench} test end-to-end analytics over raw projects and data lakes without providing reference ontologies (and often contain unaudited reference-answer errors). Conversely, ontology-grounded agents such as OG-RAG~\citep{ograg} and AgentOnto~\citep{agentonto} demonstrate that ontologies can guide retrieval and enterprise analytics, yet assume an accurate ontology is already given. \bench{} bridges these two lines by auditing real enterprise data and analytical tasks from existing benchmarks and pairing every unit with an executable gold ontology, enabling controlled evaluation of ontology construction (\Tone{}), downstream utility versus negative transfer (\Ttwo{}), and feedback-driven repair (\Tthree{}).

\section{Problem Formulation and Benchmark Construction}
\label{sec:construction}

\subsection{Problem Formulation}
\label{sec:formulation}

\paragraph{Data unit} A data unit $U = (F, Q)$ consists of a collection of raw files $F$ stored in heterogeneous forms (e.g., tables, spreadsheets, raw text files, and data dictionaries) together with a set of analytical questions $Q$ paired with reference answers. Crucially, $F$ is given only as an unlinked data lake: cross-file relationships, foreign keys, parse specifications, and schema metadata are not provided.

\paragraph{Ontology} An ontology $\mathcal{O}$ for a data unit $U$ is a structured, machine-readable specification organized into three layers:
\begin{itemize}
  \item \textbf{Semantic layer (S)} grounds raw files into queryable semantic tables. It specifies file-level parse rules and reshaping transforms (such as unpivoting wide tables), primary keys and table grains, physical join paths (including composite keys, non-equi join types, and directional cardinalities), derived metric definitions, and column-level datatypes, units, coded value labels, and sentinel markers.
  \item \textbf{Mapping layer (M)} bridges the physical representation in $S$ and the conceptual schema in $O$. It binds physical columns and expressions to domain concepts and entity roles, reconciles naming and formatting mismatches across tables, specifies how keys identify entity instances, and defines conditional mappings for polysemous columns whose meaning depends on companion discriminator fields.
  \item \textbf{Ontology layer (O)} captures the abstract, storage-independent semantics of the domain. It defines entity types and value types, semantic relationships with directional roles and descriptions, inheritance hierarchies across entity classes, and executable domain constraints (such as value bounds, enumerations, and structural invariants) that hold over the underlying data.
\end{itemize}

\paragraph{\Tone{} Construct} Given only the unlinked raw files $F$, with all explicit schema ground truth and inter-file links absent and the question set $Q$ completely hidden, the task is to induce and construct an accurate three-layer ontology $\mathcal{O}$ directly from $F$. The constructed ontology must be internally valid, consistent with the raw data, and aligned with the domain semantics captured by a human-verified reference ontology.

\paragraph{\Ttwo{} Utilize} Given a question $q \in Q$, the raw files $F$, and an ontology $\mathcal{O}$, the task is to answer $q$ over $F$ by leveraging the semantic and structural specifications in $\mathcal{O}$. Specifically, \Ttwo{} evaluates whether an agent can accurately interpret the declared semantics in $\mathcal{O}$, ground them onto the underlying files in $F$, and exploit them to complete downstream analytical tasks more effectively.

\paragraph{\Tthree{} Refine} We partition the question set into a training split $Q_{\mathrm{train}}$ and a disjoint held-out test split $Q_{\mathrm{test}}$ ($Q = Q_{\mathrm{train}} \sqcup Q_{\mathrm{test}}$). Given an initial ontology $\mathcal{O}$, the raw files $F$, and downstream failure feedback observed on $Q_{\mathrm{train}}$ (without access to $Q_{\mathrm{test}}$), the task is to refine $\mathcal{O}$ into an improved ontology $\mathcal{O}'$ that corrects underlying structural and semantic defects rather than overfitting to training items, measured by both intrinsic quality and generalization on the unseen split $Q_{\mathrm{test}}$.

\subsection{Data Sources and Units}
\label{sec:sources}

We construct \bench{} from four complementary public sources, each contributing data units $U = (F, Q)$ that differ in scale, schema structure, and raw file form (Table~\ref{tab:sources}). Specifically:
(i)~\textbf{BI-Bench}~\citep{bibench} contributes 83 Power BI business intelligence projects comprising 868 raw CSV exports (some stored in wide or transposed layouts) and 94 analytical questions across commerce, finance, operations, and healthcare;
(ii)~\textbf{FDABench}~\citep{fdabench} contributes 10 relational databases from the BIRD SQLite split (65 exported table files and 118 audited questions) spanning retail sales, sports, finance, bioinformatics, and public statistics;
(iii)~\textbf{RelBench}~\citep{relbench} contributes 10 large-scale multi-table relational databases (73 table files, used for \Tone{} construction only without $Q$) covering e-commerce, SAP ERP, clinical trials, and online communities; and
(iv)~\textbf{KramaBench}~\citep{kramabench} contributes 6 complex domain data lakes across archeology, astronomy, biomedical research, environmental monitoring, legal consumer protection, and wildfire response, totaling 1{,}742 raw files and 99 questions.
Overall, \bench{} spans 109 data units, 2{,}748 raw files, and 311 audited downstream questions (filtered from 331 original candidates; \S\ref{sec:errata}) across enterprise, scientific, and public-sector domains, providing a rich heterogeneous data-lake testbed for ontology construction, utilization, and repair. In every case, shipped schema ground truth (Power BI relationships and transforms, SQLite DDL, BIRD column descriptions, and RelBench key manifests) is masked from $F$ during evaluation, leaving only the unlinked raw files.

\begin{table}[h]
\centering
\caption{Data sources in \bench{}.}
\label{tab:sources}
\small
\begin{tabularx}{\textwidth}{l r r r r X}
\toprule
Source & Units & Raw files & Orig.\ Q & Fil.\ Q & Forms \\
\midrule
BI-Bench~\citep{bibench} & 83 & 868 & 100 & 94 & CSV exports (some wide or transposed) \\
FDABench~\citep{fdabench} & 10 & 65 & 127 & 118 & Parquet exports of SQLite tables \\
RelBench~\citep{relbench} & 10 & 73 & \multicolumn{1}{c}{-} & \multicolumn{1}{c}{-} & Parquet exports of relational tables \\
KramaBench~\citep{kramabench} & 6 & 1{,}742 & 104 & 99 & CSV, multi-sheet xlsx, fixed-width text (\texttt{.dat}, \texttt{.lst}, \texttt{.tle}, \texttt{.sp3}), HTML tables, CDF, GeoPackage, NumPy archives, data dictionaries \\
\midrule
Total & 109 & 2{,}748 & 331 & 311 & \\
\bottomrule
\end{tabularx}
\end{table}

\subsection{Ontology Format}
\label{sec:format}

Each ontology $\mathcal{O}$ is serialized in the Apache Ossie format~\citep{ossie} as three linked YAML files corresponding to the semantic layer (stored as Ossie's \texttt{semantic\_model} file), mapping layer (\texttt{mapping}), and ontology layer (\texttt{ontology}), preserving Ossie's native \texttt{description} and \texttt{ai\_context} fields for concept definitions and usage hints.

Because core Ossie targets pre-loaded warehouse tables, it omits several execution-critical realities of raw data lakes: how an arbitrary file is parsed and reshaped into a table, when tables link through non-equality joins (such as time windows, as-of matching, or spatial containment), what coded values or row-dependent units mean, and how a single polysemous column shifts meaning according to a companion discriminator column. Rather than breaking compatibility with a bespoke schema, we store these additions (along with conditional mappings and item-level audit metadata) inside Ossie's official \texttt{custom\_extensions} slot under the vendor tag \texttt{EOB}, keeping every file valid under standard Ossie schemas. A companion checker verifies these extensions and all cross-layer references (such as ensuring every mapping resolves to an existing modeled column), and internal annotation metadata (provenance, confidence, and review notes) is stripped before any ontology is exposed to a downstream solver (\S\ref{sec:t2protocol}).

\subsection{Gold Ontology Annotation}
\label{sec:gold}

\paragraph{AI pre-annotation} Writing a three-layer ontology from scratch for a BI project with over 300 columns or a scientific data lake with 22 tables (some exceeding one million rows) is impractical for human annotators. We therefore generated a primary draft for each of the 109 units using \ClaudeCode{} (Claude Opus 5.5, \texttt{xhigh} effort) with access to the raw files, source schema artifacts (Power BI models, SQLite DDL, BIRD descriptions, and RelBench key manifests), downstream questions, and search. The annotation agent was instructed to convert shipped ground truth faithfully (flagging suspected source errors only in internal notes), verify every structural claim directly against the data (key uniqueness, join inclusion, value distributions, and sentinel values), attach a calibrated confidence score in $[0, 1]$ to each item, and never leak question-specific hints into solver-visible fields. Each draft was required to pass the official Ossie validators, our extension checker, and an answerability check. Across all 109 units, this produced 12{,}902 confidence-scored declarations, of which 12{,}464 (96.6\%) were high-confidence ($\ge 0.8$) and 438 (3.4\%) were low-confidence ($< 0.8$).

\paragraph{Human review} Rather than spreading manual effort uniformly, seven reviewers audited the highest-risk subset: all low-confidence items, all 380 AI-inferred joins, all 183 natural-language-only rules, and every downstream question that the draft failed to reproduce (2{,}105 ontology items and 258 questions in total). Disputed cases followed three fixed adjudication rules: (i) record cardinality strictly as the empirical relation between table grains, (ii) strip unverifiable currency, unit, or code assertions unless backed by positive evidence (hedging speculative claims), and (iii) reject keyless joins inferred only from arithmetic agreement. Overall, 1{,}383 reviewed items (65.7\%) were accepted and 722 (34.3\%) were modified or rejected, yielding 337 logged errors (2.6\% of all draft items, primarily unit, sentinel, cardinality, grain, and hedging fixes; Table~\ref{tab:gold_audit}) alongside 124 defective source reference answers (\S\ref{sec:errata}).

\paragraph{Executable verification and discrepancy audit} For the remaining high-confidence declarations ($\ge 0.8$), we first run an executable structural check directly against the raw files. 100\% of all 22{,}368 executable checks pass across table loading, parse consistency, field expressions, primary keys, table grains, mapping expressions, and join inclusion and cardinality, fixing 51 structural defects from the draft with zero regressions. Second, based on \Tone{} performance, we inspect the error cases of strong models and select 11 units for further human screening and review (confirming 8, adding missing join conditions in 3), yielding the gold ontology.

\begin{wrapfigure}{r}{0.48\textwidth}
\vspace{-8pt}
\centering
\includegraphics[width=0.47\textwidth]{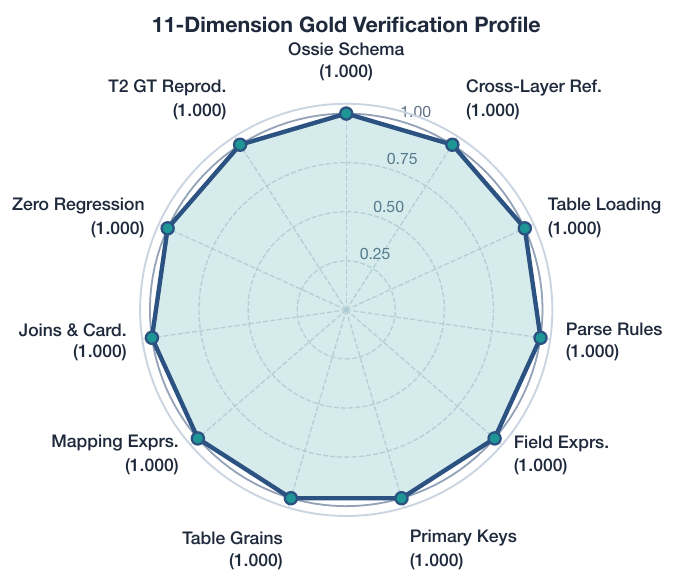}
\caption{Eleven-dimension independent verification profile of the gold ontology: 100\% across all eleven dimensions.}
\label{fig:gold_quality}
\vspace{-6pt}
\end{wrapfigure}
\noindent{\bfseries\color{kcNavy}Scale, quality profile, and draft-to-gold comparison.}\hspace{0.6em}Tables~\ref{tab:gold_scale} and~\ref{tab:gold_audit} summarize the three-layer scale and annotation audit statistics across all 109 units, while Figure~\ref{fig:gold_quality} plots the eleven-dimension non-circular verification profile against schema validators, physical data invariants, and downstream execution. On the 311 filtered \Ttwo{} tasks, the gold ontology achieves 100\% downstream ground-truth reproduction (311 of 311 across BI-Bench, KramaBench, and FDABench, plus 138 of 138 verifiable SQL splits on RelBench). Compared against the gold ontology, the initial \ClaudeCode{} draft achieves 0.998 on our eleven-metric objective suite (S 0.997, M 1.000, O 0.998) and 0.973 on the two-judge subjective suite (DeepSeek 0.966, GLM 0.980), showing that the draft captured the global structure well while targeted human review and executable verification eliminated unsupported assertions and high-risk edge-case errors.

\begin{table}[ht]
\centering
\caption{Three-layer scale of the gold ontology across all 109 units.}
\label{tab:gold_scale}
\small
\setlength{\tabcolsep}{4pt}
\resizebox{\textwidth}{!}{%
\begin{tabular}{l r rrrr rrrr r}
\toprule
& & \multicolumn{4}{c}{Semantic Layer (S)} & \multicolumn{4}{c}{Ontology Layer (O)} & \multicolumn{1}{c}{Mapping Layer (M)} \\
\cmidrule(lr){3-6}\cmidrule(lr){7-10}\cmidrule(lr){11-11}
Source & Units & Tables & Fields & Joins & Metrics & Entities & Value Types & Concept Rels & Constraints & Concept Maps \\
\midrule
BI-Bench & 83 & 868 & 6{,}779 & 901 & 440 & 943 & 2{,}748 & 4{,}977 & 1{,}537 & 819 \\
FDABench & 10 & 67 & 508 & 85 & 5 & 95 & 238 & 494 & 180 & 77 \\
RelBench & 10 & 75 & 713 & 97 & 55 & 120 & 345 & 740 & 258 & 98 \\
KramaBench & 6 & 147 & 1{,}235 & 144 & 33 & 145 & 407 & 1{,}018 & 300 & 121 \\
\midrule
Total & 109 & 1{,}157 & 9{,}235 & 1{,}227 & 533 & 1{,}303 & 3{,}738 & 7{,}229 & 2{,}275 & 1{,}115 \\
\bottomrule
\end{tabular}}
\end{table}

\begin{table}[ht]
\centering
\caption{Gold ontology audit statistics across the four sources: draft confidence, human review outcomes, repaired structural and semantic errors, and defective source reference answers.}
\label{tab:gold_audit}
\small
\setlength{\tabcolsep}{4.5pt}
\resizebox{\textwidth}{!}{%
\begin{tabular}{l r r r r r r r r}
\toprule
Source & \makecell[r]{Draft\\Items} & \makecell[r]{High Confidence\\($\ge 0.8$)} & Reviewed & Accepted & \makecell[r]{Modified /\\Rejected} & \makecell[r]{Structural\\Errors} & \makecell[r]{Semantic\\Errors} & \makecell[r]{Questions\\Wrong} \\
\midrule
BI-Bench & 9{,}048 & 8{,}687 (96.0\%) & 1{,}799 & 1{,}118 & 681 & 14 & 289 & 0 \\
FDABench & 856 & 844 (98.6\%) & 44 & 40 & 4 & 0 & 4 & 113 \\
RelBench & 1{,}207 & 1{,}189 (98.5\%) & 64 & 55 & 9 & 3 & 11 & \multicolumn{1}{c}{-} \\
KramaBench & 1{,}791 & 1{,}744 (97.4\%) & 198 & 170 & 28 & 34 & 33 & 11 \\
\midrule
Total & 12{,}902 & 12{,}464 (96.6\%) & 2{,}105 & 1{,}383 & 722 & 51 & 337 & 124 \\
\bottomrule
\end{tabular}}
\end{table}

\subsection{Answer Errata and Question Pool}
\label{sec:errata}

With the verified gold ontology in place to benchmark ontology construction in \Tone{}, we next build the downstream question-answering pool for \Ttwo{} and \Tthree{}. Because RelBench's official downstream tasks are predictive machine-learning tasks over tables rather than semantic and analytical question answering, we construct the downstream evaluation pool over the remaining three sources: BI-Bench, FDABench Lite, and KramaBench.

During human review of the downstream tasks, we found that 124 of the 258 inspected questions had defective source reference answers and 45 had ambiguous wording. Wherever a question could be repaired from the raw data, we prioritized fixing it rather than discarding it: updating defective reference answers (47 tasks in the final pool across FDABench Lite and KramaBench), aligning multi-variant gold-verified reference sets (covering alternative valid SQL projections, code-versus-name representations, and canonical temporal or rounding forms), and clarifying ambiguous phrasing or unit conventions, while preserving all original answers alongside our published errata. Tasks that could not be repaired, such as those referencing files absent from the data lake, requiring unavailable external physics packages in an offline sandbox, or containing unresolvable ambiguities, were excluded directly (20 of 331 candidate tasks removed across the three sources). This yields our final \Ttwo{} pool of 311 audited questions over 94 units (99 KramaBench, 94 BI-Bench, and 118 FDABench Lite; Table~\ref{tab:sources}), all achieving 100\% reproduction under the gold ontology.

\subsection{Splits for Repair}
\label{sec:splits}

\Tthree{} requires that the repairer never sees the questions it is scored on. We construct a single model-agnostic partition over the downstream question pool, separating it into a training split (whose execution failures are exposed as repair feedback) and two disjoint held-out evaluation splits: a \emph{same-unit} split drawn from units seen during training and a \emph{cross-unit} split drawn from completely unseen units (Table~\ref{tab:splits}).

\begin{table}[h]
\centering
\caption{Statistics of the \Tthree{} repair splits.}
\label{tab:splits}
\small
\begin{tabular}{l r r r l}
\toprule
Split & Ontologies (Units) & Raw Files & Questions & Relation to Training Units \\
\midrule
Training & 50 & 633 & 118 & Feedback source \\
Held-out (Same-Unit) & 20 & 303 & 86 & Subset of training units \\
Held-out (Cross-Unit) & 44 & 1{,}997 & 107 & Disjoint (unseen units) \\
\bottomrule
\end{tabular}
\end{table}

\section{Evaluation Protocol}
\label{sec:protocol}

We evaluate the three tasks in \bench{} under a unified principle: every score is grounded in either the raw files or audited downstream execution, rather than string matching on arbitrary concept names. Below we define the abstract evaluation protocol for ontology construction (\Tone{}), downstream utilization (\Ttwo{}), and feedback-driven repair (\Tthree{}).

\subsection{\Tone{}: Column-Anchored Intrinsic Scoring}
\label{sec:t1metrics}

\paragraph{Physical column anchoring and eleven objective metrics} A built ontology and the gold ontology are free to name modeled tables, logical columns, and domain concepts differently, making name-based matching brittle. Rather than matching strings, we ground every declaration to its physical origin in the raw data lake. An \emph{anchor} is a pair \texttt{(lake\_file, source\_column)}, extracted from each table's declared raw file path and each field's source column expression (with gold tables mapped through a fixed correspondence table). When a modeled table unions multiple files (for example, four regional order CSVs), its columns and joins are expanded per raw file so that union-level and file-level modeling yield identical anchor sets. Built on this shared physical basis, we evaluate structural and semantic fidelity with eleven orthogonal metrics across the three layers (Table~\ref{tab:t1metrics}), while tracking primary key exact match, unweighted join F1, and raw column coverage separately as diagnostics rather than double-counting:
\begin{itemize}
  \item \textbf{Semantic layer (S, 5 metrics):} We first evaluate \emph{parse correctness} by loading non-columnar files under both gold and built declarations with the same executable reader and comparing row counts and column \emph{value multisets} directly rather than header names. We then score \emph{minimal unique grain} (accepting any key matching gold or verified as minimally unique directly in the raw files), \emph{semantic join F1} over table-to-table join edges stripped of table names and represented as physical anchor pairs (with composite keys kept intact and weighted by cardinality and join-type accuracy), \emph{attribute semantics} (units, value labels, and sentinels anchored to each physical column), and \emph{derived metrics F1} (operator sets over physical column anchors).
  \item \textbf{Mapping layer (M, 3 metrics):} Each entity concept is represented by the set of physical anchors mapped to it. Gold and built concepts are paired one-to-one using the Hungarian algorithm on anchor-set Jaccard similarity ($\ge 0.5$), forbidding name-only fallback; this gives \emph{concept match F1}. Using these aligned concept pairs, we score \emph{column binding F1} over \texttt{(anchor, aligned\_entity)} pairs and \emph{conditional mapping F1} over polysemous mappings matched by physical anchor overlap and discriminator columns.
  \item \textbf{Ontology layer (O, 3 metrics):} First, \emph{concept relations F1} uses the aligned concept pairs from M to translate each predicted entity-to-entity relationship onto the gold entity space and computes edge F1. Second, \emph{hierarchy F1} evaluates \texttt{extends} inheritance edges via their transitive closure, aligning anchor-less abstract parents (such as \texttt{Event}) by matching their sets of aligned descendant entities. Third, \emph{executable constraints F1} checks recall against gold \texttt{ValueType.requires} rules while executing every built SQL constraint in DuckDB against the raw data for precision (passing if syntactically valid and satisfied on $\ge 99\%$ of non-null rows, with tautological or malformed rules kept in the precision denominator to prevent gaming).
\end{itemize}

\begin{table}[t]
\centering
\caption{Eleven-metric \Tone{} objective suite across the Semantic (S), Mapping (M), and Ontology (O) layers.}
\label{tab:t1metrics}
\footnotesize
\setlength{\tabcolsep}{4pt}
\begin{tabularx}{\textwidth}{l l X}
\toprule
Layer & Metric & Scoring rule and verification \\
\midrule
\multirow{5}{*}{\textbf{S} (5)} & Parse correctness & Load non-columnar files (CSV, xlsx, text, fixed-width) with the same reader under gold and built declarations; pass if row counts match and $\ge 90\%$ of gold column value multisets are recovered. \\
 & Minimal unique grain & Pass if the declared grain matches gold or forms a minimal unique key in the raw data (dropping any single column breaks uniqueness; binary formats excluded). \\
 & Semantic join F1 & F1 over undirected column-level join edges (composite keys matched whole; distinct-column self-joins kept), weighted by cardinality accuracy (1.0 exact, 0.75 too-loose, 0.0 too-tight/missing) and $0.5\times$ when a non-equi join type (as-of, range, spatial, fuzzy) is misclassified. \\
 & Attribute semantics & Macro average per unit over normalized \emph{units} (fixed, scaled, or column-referenced), \emph{value labels} (non-trivial labels, $\ge 50\%$ key precision), and \emph{sentinel values} (\texttt{na\_values} with superset guard), excluding speculative gold items. \\
 & Derived metrics F1 & F1 over declared semantic metrics represented by their aggregation operator set and referenced physical column anchors. \\
\midrule
\multirow{3}{*}{\textbf{M} (3)} & Column binding F1 & F1 over all physical \texttt{(anchor, aligned\_entity)} pairs using the one-to-one concept alignment below, penalizing both missing mappings and wrong-entity bindings. \\
 & Concept match F1 & Represent each entity concept by its mapped physical column set and match gold to built concepts one-to-one via the Hungarian algorithm (zeroing edges with Jaccard $< 0.5$). \\
 & Conditional mapping F1 & F1 over non-trivial conditional/polysemous column mappings (excluding \texttt{when = true}), matched one-to-one by physical anchor Jaccard ($\ge 0.5$) with overlapping discriminator columns. \\
\midrule
\multirow{3}{*}{\textbf{O} (3)} & Concept relations F1 & F1 over entity-to-entity relationships mapped through aligned concepts (forbidding name fallback on column-anchored concepts; self-loops kept). \\
 & Hierarchy F1 & Transitive-closure inheritance F1 over \texttt{extends} edges, aligning anchor-less abstract parents (such as \texttt{Event}) via descendant-set matching. \\
 & Executable constraints F1 & F1 over \texttt{ValueType.requires} clauses verified in DuckDB ($\ge 99\%$ non-null row hold rate; tautologies such as \texttt{IS NOT NULL} filtered from recall but kept in the precision denominator). \\
\bottomrule
\end{tabularx}
\end{table}

\paragraph{Layered subjective quality} Structural metrics alone cannot evaluate the natural-language descriptions and \texttt{ai\_context} usage hints that downstream agents rely on. To keep evaluation tractable and avoid rewarding sparse outputs that skip hard items, we score a fixed 6{,}360-item set of semantically consequential elements across all 109 gold units (3{,}119 overviews, tables, and high-semantics fields in S; 1{,}938 field and conditional mapping paths in M; and 1{,}303 \texttt{EntityType} concepts in O). Missing or empty items score zero without invoking a judge, while the conditional average over emitted items (\emph{Covered}) is reported alongside to separate coverage from prose quality. Each item combines its \texttt{description} and \texttt{ai\_context} instructions and is rated on a 0 to 3 scale. S and O items are judged on three criteria: \emph{factual accuracy} (consistency with the data and domain), \emph{groundedness} (avoiding unsupported assertions such as guessed currencies, units, or rules), and \emph{completeness} (capturing key analytical caveats such as sentinel markers or scope limits). M items are judged on two criteria: \emph{role fidelity} (explaining how a column maps to its entity role) and \emph{clarity on ambiguous columns} (documenting polysemous or conditional behavior). Every run is scored independently by DeepSeek-V4.1-Flash and GLM-5.3-Flash using the gold text as a reference; we report their mean in the main results and provide per-judge scores, agreement, and bias checks in Appendix~\ref{app:dualjudge}.

\subsection{\Ttwo{}: Leakage-Controlled Downstream Evaluation}
\label{sec:t2protocol}

Given raw files $F$, an optional ontology $\mathcal{O}$, and analytical questions $Q$, \Ttwo{} measures whether $\mathcal{O}$ helps a solver agent answer $Q$ accurately and efficiently over $F$.

\paragraph{Workspace isolation and ontology sanitization} Each run places the solver in a fresh sandboxed workspace containing a read-only, masked copy of $F$ and, when provided, a sanitized \texttt{ontology/} directory. Before any ontology is exposed to the solver, all internal annotation metadata (provenance, review status, confidence scores, and review notes) is stripped so that notes citing benchmark questions cannot leak. The solver writes structured answer files (and CSV outputs for table questions), while all trajectories, tool calls, and token counts are logged and audited post hoc for workspace isolation.

\paragraph{Answer grading} Submitted answers are graded automatically against audited ground truth using each source benchmark's official metric: BI-Bench and FDABench use binary exact table execution accuracy (EX, comparing multiset rows against all gold-verified reference variants under canonical date, time, and rounding normalization), whereas KramaBench uses its official continuous $[0, 1]$ task score (covering exact or approximate numeric tolerances, list F1, multi-variant reference sets, and token F1 for approximate strings).

\subsection{\Tthree{}: Feedback-Driven Repair}
\label{sec:t3protocol}

Given an initial ontology $\mathcal{O}$, the raw files $F$, and a partition of the question set into $Q_{\mathrm{train}} \sqcup Q_{\mathrm{test}}$, \Tthree{} evaluates whether an agent can diagnose and fix genuine defects in $\mathcal{O}$ from downstream failure feedback without overfitting to the training split.

\paragraph{Feedback interface and information boundary} For each training question in $Q_{\mathrm{train}}$ that a fixed solver misses in \Ttwo{}, the repairer receives the question text, the solver's answer and reasoning notes, the verified reference answer, and the evaluator's mismatch detail, while all held-out questions $Q_{\mathrm{test}}$ and gold ontologies remain strictly hidden. Given read-only access to the raw files $F$ and the initial ontology $\mathcal{O}$, the repairer diagnoses systematic defects, updates $\mathcal{O}$ into $\mathcal{O}'$ (including generalizing fixes across units), and validates every modified unit against the official Ossie and \texttt{EOB} checkers. Before downstream re-evaluation, all edited files are audited to strip any leaked question-specific hints or reference values without altering structural definitions.

\paragraph{Evaluation protocols} We evaluate the refined ontology $\mathcal{O}'$ along two complementary axes: (i)~\textbf{intrinsic quality change}, measuring whether \Tone{} objective and subjective scores improve relative to $\mathcal{O}$ both overall and on modified units, separated by in-scope (seen) versus out-of-scope (unseen) units; and (ii)~\textbf{downstream generalization}, measuring paired accuracy changes on unseen same-unit and cross-unit questions in $Q_{\mathrm{test}}$ (with leakage-free $Q_{\mathrm{train}}$ recovery as a local repair diagnostic), while using unchanged units to calibrate stochastic rerun noise.
\section{\Tone{} Results: Ontology Construction}
\label{sec:t1}

\paragraph{Experimental setup} We evaluate four ontology builders across two paradigms: two dedicated systems and two general-purpose coding agents. Among dedicated builders, \emph{\AO{}}~\citep{autoontology} imports raw files into DuckDB and compiles an Ossie ontology via an embedding- and reranker-assisted metadata pipeline, while \emph{\OGDA{}}~\citep{ogda} iteratively proposes entities and links and validates structural hypotheses against the data. Among coding agents, \emph{\Codex{}} and \emph{\ClaudeCode{}} operate inside a network-denied sandbox under a shared prompt. All four harnesses are evaluated with two shared models (GLM-5.3-Flash and DeepSeek-V4.1-Flash) plus frontier proprietary backbones (GPT-6.1-sol on both dedicated builders, and each coding agent's native frontier model: GPT-6.1-sol for \Codex{} and Claude Opus 5.5 for \ClaudeCode{}), yielding 12 configurations across all 109 units (runtime details in Appendix~\ref{app:cost}).

\begin{table}[t]
\centering
\caption{\Tone{} per-source intrinsic scores. Obj.: eleven-metric objective score; Subj.: two-judge mean subjective score. (Bold: best; underlined: second best.)}
\label{tab:t1}
\small
\setlength{\tabcolsep}{4.5pt}
\begin{tabular}{l l cc cc cc cc}
\toprule
& & \multicolumn{2}{c}{BI-Bench} & \multicolumn{2}{c}{FDABench} & \multicolumn{2}{c}{RelBench} & \multicolumn{2}{c}{KramaBench} \\
\cmidrule(lr){3-4}\cmidrule(lr){5-6}\cmidrule(lr){7-8}\cmidrule(lr){9-10}
Harness & LLM & Obj. & Subj. & Obj. & Subj. & Obj. & Subj. & Obj. & Subj. \\
\midrule
\multirow{3}{*}{\ClaudeCode{}} & Claude Opus 5.5 & \textbf{0.695} & \underline{0.693} & \textbf{0.712} & \textbf{0.740} & 0.696 & \underline{0.717} & \underline{0.250} & \textbf{0.426} \\
& DeepSeek-V4.1-Flash & 0.619 & 0.632 & 0.580 & 0.704 & \underline{0.707} & 0.664 & 0.233 & 0.368 \\
& GLM-5.3-Flash & 0.577 & 0.613 & 0.558 & 0.666 & 0.681 & 0.692 & 0.180 & 0.363 \\
\midrule
\multirow{3}{*}{\Codex{}} & GPT-6.1-sol & \underline{0.637} & \textbf{0.706} & \underline{0.662} & \underline{0.730} & \textbf{0.715} & \textbf{0.722} & \textbf{0.270} & \underline{0.395} \\
& DeepSeek-V4.1-Flash & 0.589 & 0.603 & 0.648 & 0.679 & 0.629 & 0.678 & 0.167 & 0.296 \\
& GLM-5.3-Flash & 0.459 & 0.461 & 0.309 & 0.304 & 0.440 & 0.403 & 0.134 & 0.268 \\
\midrule
\multirow{3}{*}{\AO{}} & GPT-6.1-sol & 0.279 & 0.454 & 0.316 & 0.563 & 0.390 & 0.525 & 0.048 & 0.193 \\
& DeepSeek-V4.1-Flash & 0.277 & 0.430 & 0.299 & 0.492 & 0.383 & 0.484 & 0.048 & 0.178 \\
& GLM-5.3-Flash & 0.279 & 0.437 & 0.306 & 0.532 & 0.389 & 0.493 & 0.048 & 0.189 \\
\midrule
\multirow{3}{*}{\OGDA{}} & GPT-6.1-sol & 0.357 & 0.511 & 0.348 & 0.602 & 0.397 & 0.583 & 0.110 & 0.306 \\
& DeepSeek-V4.1-Flash & 0.369 & 0.524 & 0.368 & 0.612 & 0.375 & 0.535 & 0.127 & 0.311 \\
& GLM-5.3-Flash & 0.376 & 0.542 & 0.385 & 0.635 & 0.436 & 0.624 & 0.098 & 0.293 \\
\bottomrule
\end{tabular}
\end{table}

\begin{table}[t]
\centering
\caption{\Tone{} layer breakdown across all four datasets. (Bold: best; underlined: second best.)}
\label{tab:t1layers}
\small
\setlength{\tabcolsep}{5pt}
\begin{tabular}{l l rrrr rrrr}
\toprule
& & \multicolumn{4}{c}{Objective (11 metrics)} & \multicolumn{4}{c}{Subjective (2-judge mean)} \\
\cmidrule(lr){3-6}\cmidrule(lr){7-10}
Harness & LLM & S & M & O & Avg. & S & M & O & Avg. \\
\midrule
\multirow{3}{*}{\ClaudeCode{}} & Claude Opus 5.5 & \textbf{0.640} & \textbf{0.598} & \underline{0.527} & \textbf{0.588} & \textbf{0.696} & \underline{0.724} & \underline{0.513} & \textbf{0.644} \\
& DeepSeek-V4.1-Flash & \underline{0.567} & 0.562 & 0.474 & 0.535 & 0.639 & 0.658 & 0.479 & 0.592 \\
& GLM-5.3-Flash & 0.509 & 0.534 & 0.454 & 0.499 & 0.649 & 0.671 & 0.432 & 0.584 \\
\midrule
\multirow{3}{*}{\Codex{}} & GPT-6.1-sol & 0.561 & \underline{0.597} & \textbf{0.555} & \underline{0.571} & \underline{0.663} & \textbf{0.735} & \textbf{0.516} & \underline{0.638} \\
& DeepSeek-V4.1-Flash & 0.504 & 0.586 & 0.434 & 0.508 & 0.631 & 0.675 & 0.385 & 0.564 \\
& GLM-5.3-Flash & 0.338 & 0.393 & 0.275 & 0.335 & 0.384 & 0.479 & 0.214 & 0.359 \\
\midrule
\multirow{3}{*}{\AO{}} & GPT-6.1-sol & 0.233 & 0.455 & 0.086 & 0.258 & 0.516 & 0.507 & 0.278 & 0.434 \\
& DeepSeek-V4.1-Flash & 0.220 & 0.455 & 0.079 & 0.252 & 0.455 & 0.475 & 0.258 & 0.396 \\
& GLM-5.3-Flash & 0.226 & 0.456 & 0.084 & 0.255 & 0.464 & 0.493 & 0.280 & 0.413 \\
\midrule
\multirow{3}{*}{\OGDA{}} & GPT-6.1-sol & 0.342 & 0.477 & 0.091 & 0.303 & 0.654 & 0.570 & 0.277 & 0.501 \\
& DeepSeek-V4.1-Flash & 0.343 & 0.489 & 0.097 & 0.310 & 0.635 & 0.565 & 0.286 & 0.495 \\
& GLM-5.3-Flash & 0.354 & 0.503 & 0.114 & 0.324 & 0.647 & 0.609 & 0.316 & 0.524 \\
\bottomrule
\end{tabular}
\end{table}

\begin{figure}[t]
\centering
\includegraphics[width=\textwidth]{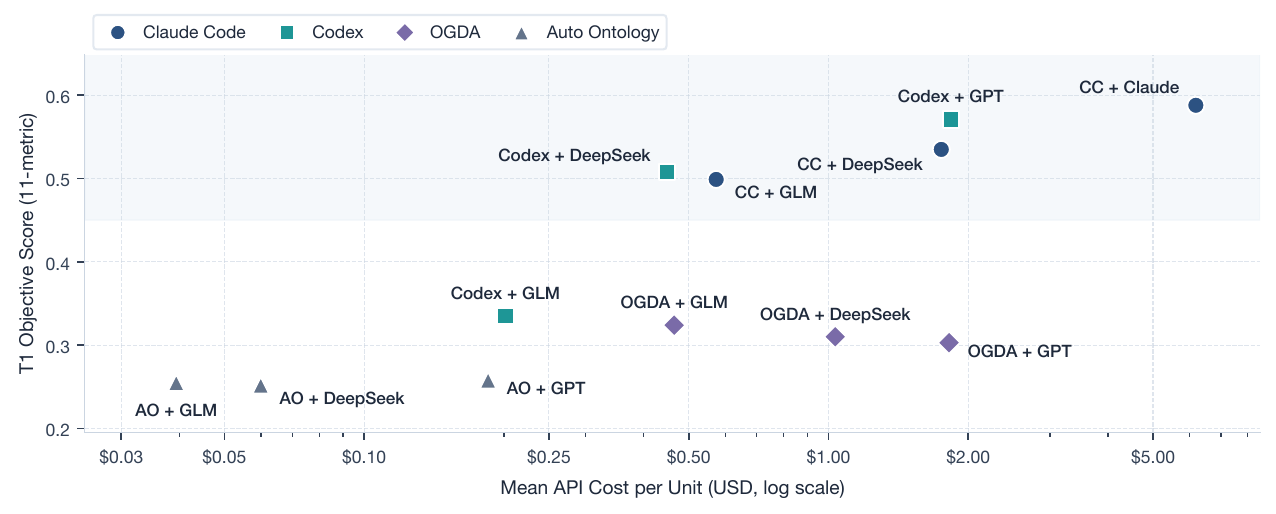}
\caption{\Tone{} objective score versus mean API cost per unit (USD, log scale), computed from total input and output tokens at standard list prices.}
\label{fig:t1}
\end{figure}

\paragraph{Coding agents outperform dedicated builders in quality} Across all four sources and all three layers (Tables~\ref{tab:t1} and~\ref{tab:t1layers}; full per-metric and per-judge breakdowns in Appendices~\ref{app:t1detail} to \ref{app:dualjudge}), general-purpose coding agents consistently outrank dedicated ontology builders under both objective and subjective scoring, with \ClaudeCode{} (Claude Opus 5.5) and \Codex{} (GPT-6.1-sol) leading in identical order and complementing each other across S-layer metrics and O-layer structure. Inspecting coding-agent trajectories reveals why: rather than inferring schemas from static metadata alone, they execute a three-stage closed loop that profiles raw files with Python (verifying parse rules, minimal grains, join overlaps, sentinels, and formulas), synthesizes the three-layer YAML programmatically, and runs iterative self-validation before finishing. Dedicated builders instead operate as open-loop pipelines that omit entire constructs such as derived metrics, conditional mappings, value constraints, and hierarchies. Consequently, while \OGDA{} writes strong descriptions for the elements it covers, omitting entities and analytical caveats lowers its full-set subjective score; \AO{} covers raw columns broadly but struggles with concept binding and S-layer semantics. Figure~\ref{fig:t1} shows a clear quality-versus-cost tradeoff under standard API pricing: open-weight coding agents achieve strong quality at moderate spend (around \$0.50 per unit), frontier models push quality further at higher cost, \AO{} occupies the lowest-cost corner, and \OGDA{} outperforms \AO{} across both quality metrics at mid-range spend.

\paragraph{Heterogeneous data lakes remain the main bottleneck} As shown in Table~\ref{tab:t1layers}, even the strongest coding agents leave over 40\% of the objective score unrealized, losing points primarily on conditional mappings, derived metrics, parse correctness, attribute semantics, and O-layer structure. Across data sources (Table~\ref{tab:t1}), heterogeneous data lakes in KramaBench are by far the hardest regime for every builder: non-trivial layouts such as fixed-width files, multi-row headers, footnotes, HTML tables, and scientific formats impede accurate parsing before schema or join inference can succeed, and large multi-file lakes also trigger timeouts for database-import pipelines such as \AO{}.

\paragraph{Auditing family bias toward Claude} Because the gold ontology was revised from a Claude draft, we check whether \Tone{} rankings are biased toward Claude (Appendix~\ref{app:bias}). First, on data-verifiable metrics, the two leading builders show complementary strengths rather than a uniform Claude advantage: \ClaudeCode{} leads on derived-metric coverage and attribute semantics, whereas \Codex{} leads on O-layer structure and column binding. Second, on the subset of units whose structure human reviewers edited, the gap between the two frontier models is slightly smaller than on unedited units. Together, these checks indicate that \Tone{} rankings reflect genuine construction differences rather than draft-family bias.

\section{\Ttwo{} Results: Downstream Utility of Ontologies}
\label{sec:t2}

\paragraph{Experimental setup} We evaluate five sandboxed coding-agent solvers over the 311 \Ttwo{} questions: \Codex{} (GLM-5.3-Flash, DeepSeek-V4.1-Flash, GPT-6.1-sol) and \ClaudeCode{} (DeepSeek-V4.1-Flash, Claude Opus 5.5). Each solver is tested under \none{} (raw files only), \gold{} (human-verified ontology), \pred{} (its own \Tone{} ontology, falling back to \none{} if missing), and cross-built ontologies under two transfer settings (varying the builder harness under a fixed LLM, and varying the builder LLM under a fixed harness), totaling 31 configurations. Source-official metrics and the 311-question mean are scaled 0 to 100, with significance assessed via a paired permutation test ($p < 0.05$; Appendix~\ref{app:t2full}).

\begin{table}[t]
\centering
\caption{Main \Ttwo{} results across 311 questions under source-official metrics. Significance: (sig.) $p < 0.05$, (ns) $p \ge 0.05$; exact $p$ values in Appendix~\ref{app:t2full}.}
\label{tab:t2main}
\small
\setlength{\tabcolsep}{4pt}
\resizebox{\textwidth}{!}{%
\begin{tabular}{l l r r r r r r}
\toprule
Solver & Ontology & BI-Bench & FDABench & KramaBench & Overall & vs.\ \none{} & \gold{} $-$ \pred{} \\
\midrule
\Codex{} + GLM-5.3-Flash & \none{} & 79.8 & 69.5 & 75.3 & 74.5 & - & - \\
 & \pred{} & 77.7 & 77.1 & 77.6 & 77.4 & +3.0 (ns) & - \\
\rowcolor{kcMist} & \gold{} & \textbf{85.1} & \textbf{88.1} & \textbf{89.4} & \textbf{87.6} & \textbf{+13.2 (sig.)} & \textbf{+10.2 (sig.)} \\
\midrule
\Codex{} + DeepSeek-V4.1-Flash & \none{} & 76.6 & 78.8 & 84.7 & 80.0 & - & - \\
 & \pred{} & 80.9 & 74.6 & 84.9 & 79.8 & $-0.3$ (ns) & - \\
\rowcolor{kcMist} & \gold{} & \textbf{86.2} & \textbf{90.7} & \textbf{94.9} & \textbf{90.7} & \textbf{+10.6 (sig.)} & \textbf{+10.9 (sig.)} \\
\midrule
\ClaudeCode{} + DeepSeek-V4.1-Flash & \none{} & 74.5 & 74.6 & 85.6 & 78.1 & - & - \\
 & \pred{} & 73.4 & 77.1 & 90.6 & 80.3 & +2.2 (ns) & - \\
\rowcolor{kcMist} & \gold{} & \textbf{87.2} & \textbf{83.9} & \textbf{94.7} & \textbf{88.4} & \textbf{+10.3 (sig.)} & \textbf{+8.1 (sig.)} \\
\midrule
\Codex{} + GPT-6.1-sol & \none{} & 88.3 & 79.7 & 94.4 & 86.9 & - & - \\
 & \pred{} & 81.9 & 82.2 & 90.0 & 84.6 & $-2.4$ (ns) & - \\
\rowcolor{kcMist} & \gold{} & \textbf{92.6} & \textbf{94.9} & \textbf{98.0} & \textbf{95.2} & \textbf{+8.2 (sig.)} & \textbf{+10.6 (sig.)} \\
\midrule
\ClaudeCode{} + Claude Opus 5.5 & \none{} & 86.2 & 81.4 & 93.0 & 86.5 & - & - \\
 & \pred{} & 83.0 & 89.0 & 91.7 & 88.0 & +1.5 (ns) & - \\
\rowcolor{kcMist} & \gold{} & \textbf{95.7} & \textbf{95.8} & \textbf{98.2} & \textbf{96.5} & \textbf{+10.0 (sig.)} & \textbf{+8.5 (sig.)} \\
\bottomrule
\end{tabular}}
\end{table}

\begin{table}[t]
\centering
\caption{Cross-builder transfer: \Codex{} solvers evaluated with ontologies built by all four harnesses using the same LLM. (Bold: best overall; underlined: best built ontology.)}
\label{tab:exp1}
\small
\setlength{\tabcolsep}{5pt}
\begin{tabular}{l r r r r r r r}
\toprule
Solver LLM & \none{} & \AO{} & \OGDA{} & \Codex{} & \ClaudeCode{} & \gold{} & Best built $-$ \gold{} \\
\midrule
\multicolumn{8}{l}{\textit{BI-Bench (94 questions)}} \\
GLM-5.3-Flash & 79.8 & 75.5 & 76.6 & \underline{77.7} & 72.3 & \textbf{85.1} & $-7.4$ \\
DeepSeek-V4.1-Flash & 76.6 & 77.7 & 78.7 & \underline{80.9} & 73.4 & \textbf{86.2} & $-5.3$ \\
GPT-6.1-sol & 88.3 & 86.2 & \underline{89.4} & 81.9 & - & \textbf{92.6} & $-3.2$ \\
\midrule
\multicolumn{8}{l}{\textit{FDABench (118 questions)}} \\
GLM-5.3-Flash & 69.5 & 73.7 & \underline{78.8} & 77.1 & 75.4 & \textbf{88.1} & $-9.3$ \\
DeepSeek-V4.1-Flash & 78.8 & 78.8 & 78.0 & 74.6 & \underline{83.1} & \textbf{90.7} & $-7.6$ \\
GPT-6.1-sol & 79.7 & \underline{85.6} & 83.1 & 82.2 & - & \textbf{94.9} & $-9.3$ \\
\midrule
\multicolumn{8}{l}{\textit{KramaBench (99 questions)}} \\
GLM-5.3-Flash & 75.3 & \underline{85.9} & 80.2 & 77.6 & 82.2 & \textbf{89.4} & $-3.5$ \\
DeepSeek-V4.1-Flash & 84.7 & \underline{87.3} & 85.0 & 84.9 & 84.7 & \textbf{94.9} & $-7.6$ \\
GPT-6.1-sol & 94.4 & 89.6 & \underline{90.1} & 90.0 & - & \textbf{98.0} & $-7.9$ \\
\bottomrule
\end{tabular}
\end{table}

\begin{table}[t]
\centering
\caption{Cross-model transfer: overall 311-question score when pairing each solver with ontologies built by different LLMs under the same harness. (Bold: best; underlined: \pred{}.)}
\label{tab:exp2}
\small
\setlength{\tabcolsep}{6pt}
\begin{tabular}{l r r r r r}
\toprule
 & & \multicolumn{3}{c}{Ontology builder LLM (same harness)} & \\
\cmidrule(lr){3-5}
Solver & \none{} & GLM & DeepSeek & GPT / Claude & \gold{} \\
\midrule
\Codex{} + DeepSeek-V4.1-Flash & 80.0 & 84.1 & \underline{79.8} & 81.6 & \textbf{90.7} \\
\Codex{} + GPT-6.1-sol & 86.9 & 85.1 & 84.9 & \underline{84.6} & \textbf{95.2} \\
\ClaudeCode{} + DeepSeek-V4.1-Flash & 78.1 & 82.0 & \underline{80.3} & 82.5 & \textbf{88.4} \\
\ClaudeCode{} + Claude Opus 5.5 & 86.5 & 86.9 & 87.0 & \underline{88.0} & \textbf{96.5} \\
\bottomrule
\end{tabular}
\end{table}

\paragraph{Gold ontologies help every solver, while self-built ones do not} Table~\ref{tab:t2main} shows a stark divide between verified and self-built ontologies. Providing \gold{} significantly improves every solver over raw files, winning across all fifteen solver-source pairs including the strongest frontier models, with gains concentrated on hard analytical tasks where raw tables omit cleaning rules, metric formulas, or domain context. In contrast, providing a solver's own \Tone{} ontology (\pred{}) never yields a statistically significant improvement and consistently trails \gold{}. Inspecting \none{}-condition solver trajectories explains why: in virtually every run (100\% schema inspection and over 95\% file and join-key probing), coding-agent solvers already explore file layouts, column types, and cross-table keys interactively before answering. Because the solver performs an implicit on-the-fly schema discovery step during problem solving, a self-built ontology largely duplicates this exploration without contributing the verified domain semantics that \gold{} provides.

\paragraph{Cross-builder and cross-model transfer still fall short} Swapping in ontologies from other builders or stronger LLMs does not close the gap to \gold{} (Tables~\ref{tab:exp1} and~\ref{tab:exp2}). Under same-LLM cross-builder transfer (Table~\ref{tab:exp1}), built ontologies yield weak or even negative gains on BI-Bench and modest, inconsistent gains on FDABench; on the harder KramaBench data lakes, ontologies provide clearer benefits for weaker models (GLM-5.3-Flash and DeepSeek-V4.1-Flash), though not for GPT-6.1-sol. Notably, intrinsic \Tone{} quality does not translate monotonically into downstream accuracy: on KramaBench, ontologies from the two dedicated builders (\AO{} and \OGDA{}) outperform \Codex{}'s own ontologies. Under same-harness cross-model transfer (Table~\ref{tab:exp2}), pairing a solver with ontologies built by different LLMs likewise produces minor differences and never matches \gold{} (the small edge of GLM-built ontologies on DeepSeek solvers reflects fallback to \none{} on missing outputs and fewer false-positive joins). Across all five solvers, the best automatically built ontology recovers only 3\% to 43\% (median 31\%) of the gain achieved by \gold{}. Together, both transfer experiments show that current automatically constructed ontologies remain insufficient to reliably boost strong coding-agent harnesses, whose built-in exploratory loop already recovers most of the surface structure these ontologies contain.
\begin{figure}[t]
\centering
\includegraphics[width=\textwidth]{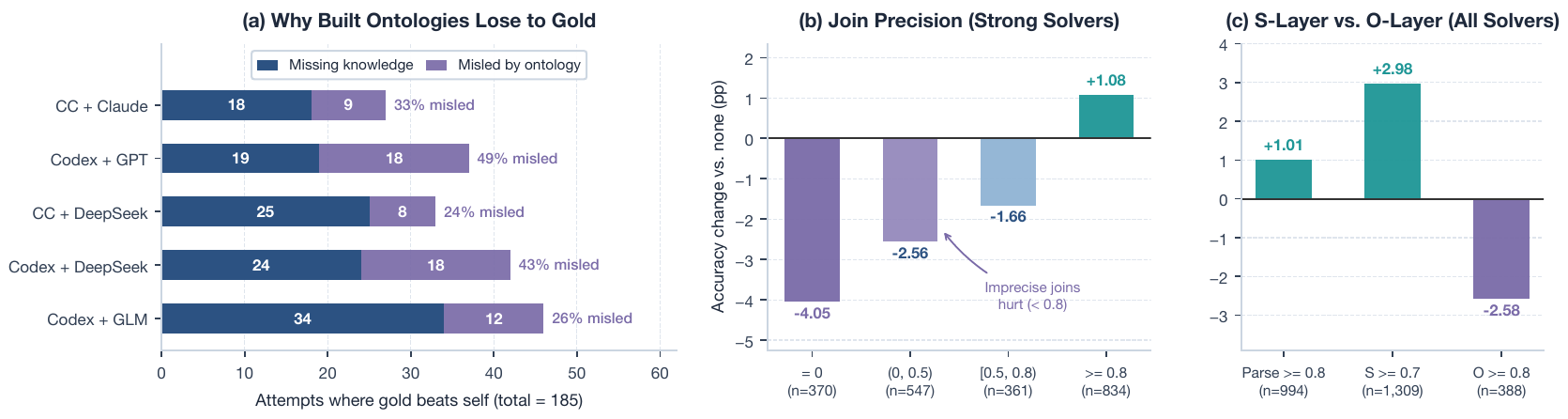}
\caption{\Ttwo{} failure mechanisms and quality drivers: (a) decomposition of the 185 attempts where \gold{} beats \pred{}; (b) downstream accuracy change by semantic join precision (strong solvers); (c) S-layer grounding versus O-layer elaboration (all solvers).}
\label{fig:t2}
\end{figure}

\paragraph{Error decomposition and join precision thresholds} To understand why built ontologies underperform, Figure~\ref{fig:t2}(a) decomposes every attempt where \gold{} beats \pred{}. Roughly two-thirds of the gap comes from \emph{missing knowledge}, where the solver fails under both raw files and \pred{} and only \gold{} supplies the required semantics, while over one-third (and nearly half on \Codex{} with GPT-6.1-sol) is \emph{pure negative transfer}, where the solver answers correctly from raw files alone but is misled by an erroneous ontology. Binning downstream attempts by intrinsic \Tone{} quality reveals a clear threshold: on strong solvers, ontologies scoring below 0.50 overall hurt accuracy, whereas those at or above 0.50 turn modestly positive. Join precision is especially decisive (Figure~\ref{fig:t2}(b)): imprecise join graphs degrade performance across every regime below 0.80 because even partially correct join paths appear credible enough for solvers to follow, and downstream gains materialize only once semantic join precision reaches at least 0.80.

\paragraph{Layer-level drivers across S, M, and O} Separating downstream performance by ontology layer reveals that physical grounding outweighs conceptual abstraction (Figure~\ref{fig:t2}(c)). High S-layer quality, especially accurate parse rules, verified grains, and reliable cross-table joins, consistently drives positive downstream gains, supported by faithful M-layer column-to-concept bindings that anchor business terms to the exact source columns without distorting raw spellings. Conversely, high O-layer scores without equally strong S- and M-layer grounding correlate with negative transfer: elaborate concept hierarchies and verbose descriptions cannot compensate for wrong joins or misparsed tables, and often steer solvers toward plausible but incorrect table paths. Even when built ontologies cross quality thresholds, they remain structurally thinner than \gold{} in operational details such as metric formulas, source spelling caveats, and cross-table filtering rules. In short, downstream accuracy is driven primarily by accurate physical grounding in the S and M layers; without it, richer O-layer conceptual elaboration does not help and can actively mislead solvers.

\begin{table}[t]
\centering
\caption{\Ttwo{} computational overhead per question across all five solvers, with relative change vs.\ \none{} in parentheses.}
\label{tab:t2cost}
\small
\setlength{\tabcolsep}{4.5pt}
\resizebox{\textwidth}{!}{%
\begin{tabular}{l r r r r r r}
\toprule
 & \multicolumn{3}{c}{Wall-clock time (s / q)} & \multicolumn{3}{c}{Output tokens (k / q)} \\
\cmidrule(lr){2-4}\cmidrule(lr){5-7}
Solver & \none{} & \pred{} & \gold{} & \none{} & \pred{} & \gold{} \\
\midrule
\Codex{} + GLM-5.3-Flash & 56.2 & 58.0 (+3.2\%) & 59.2 (+5.2\%) & 2.29 & 2.39 (+4.2\%) & 2.31 (+1.0\%) \\
\Codex{} + DeepSeek-V4.1-Flash & 30.6 & 38.7 (+26.6\%) & 31.0 (+1.5\%) & 4.31 & 4.62 (+7.1\%) & 4.44 (+2.9\%) \\
\ClaudeCode{} + DeepSeek-V4.1-Flash & 47.8 & 51.1 (+6.9\%) & \textbf{39.6 ($-$17.1\%)} & 5.74 & 5.82 (+1.4\%) & \textbf{4.53 ($-$21.1\%)} \\
\Codex{} + GPT-6.1-sol & 35.4 & 41.8 (+18.2\%) & 37.0 (+4.5\%) & 1.46 & 1.53 (+4.7\%) & \textbf{1.45 ($-$0.7\%)} \\
\ClaudeCode{} + Claude Opus 5.5 & 25.9 & 28.6 (+10.7\%) & 28.7 (+11.2\%) & 1.23 & 1.51 (+23.4\%) & 1.43 (+16.4\%) \\
\bottomrule
\end{tabular}}
\end{table}

\paragraph{Computational overhead} Beyond accuracy, noisy ontologies also impose a compute penalty (Table~\ref{tab:t2cost}). Across solvers, \gold{} keeps average latency and output token consumption close to \none{} (and reduces both substantially on \ClaudeCode{} with DeepSeek-V4.1-Flash), whereas \pred{} consistently increases wall-clock time as solvers spend extra steps reconciling conflicting ontology claims against the raw data.

\paragraph{Qualitative case studies} Concrete examples from the flips in Figure~\ref{fig:t2}(a) illustrate both failure and success modes. Under \emph{negative transfer}, built ontologies introduce: (i) \emph{scope hallucination} (KramaBench legal), where an ontology's overly broad state definition causes \Codex{} with GPT-6.1-sol to include Puerto Rico instead of restricting to the 50 US states as it does under \none{}; (ii) \emph{over-normalization} (a BI-Bench transit unit), where a built mapping renames a misspelled source column (\texttt{Sesason}) and induces solvers to ``correct'' the expected ticket-type value, breaking exact matching across all five solvers; and (iii) \emph{wrong table routing} (KramaBench biomedical), where poorly parsed built ontologies steer both frontier solvers into an unrelated phosphosite table instead of the required gene table. Under \emph{unlocks}, \gold{} supplies operational semantics absent from raw files: (i) \emph{cleaning rules} (KramaBench archeology) specifying how to normalize bibliography strings so all five solvers converge on the exact entity count; (ii) \emph{implicit metric definitions} (FDABench superstore) providing the exact customer-cost formula instead of naive revenue or margin guesses; and (iii) \emph{dimension routing} (a BI-Bench sales unit) directing solvers to take sales zones from the territory lookup table rather than an incomplete column on the fact table.

\section{\Tthree{} Results: Feedback-Driven Ontology Repair}
\label{sec:t3}

\paragraph{Experimental setup} We evaluate nine repair configurations over the 94 \Ttwo{} units: six self-repair configurations (each coding-agent builder repairing its own \Tone{} ontology) and three fixed-input configurations (\ClaudeCode{} with Claude Opus 5.5 and \Codex{} with GPT-6.1-sol or DeepSeek-V4.1-Flash repairing the same \ClaudeCode{} + GLM-5.3-Flash ontology). Each configuration runs independent per-dataset repair sessions with no wall-clock timeout, given read-only lake access, schema validators, and training-split failure diagnostics (question, solver answer and reasoning notes, verified reference answer, and mismatch detail; Appendix~\ref{app:t3prompt}). All runs pass schema validation, and a pre-evaluation diff audit removed four isolated text hints while confirming zero systemic answer copying. Each repaired ontology is re-evaluated on the 311 \Ttwo{} questions (Train, Held-out Same-unit, and Held-out Cross-unit) using its feedback solver, with significance tested by a two-sided exact McNemar test ($p < 0.05$ marked with $^*$).

\begin{table}[t]
\centering
\caption{Intrinsic ontology quality before and after \Tthree{} repair across the 94 \Ttwo{} units (eleven-metric objective score and two-judge layered subjective score; missing units score 0). \emph{Modified} restricts objective scoring to the $N_{\mathrm{mod}}$ edited units.}
\label{tab:t3repair}
\small
\setlength{\tabcolsep}{4.5pt}
\resizebox{\textwidth}{!}{%
\begin{tabular}{l l r r l r l r l}
\toprule
 & & & \multicolumn{2}{c}{Objective (All 94)} & \multicolumn{2}{c}{Objective (Modified)} & \multicolumn{2}{c}{Subjective (2-Judge)} \\
\cmidrule(lr){4-5}\cmidrule(lr){6-7}\cmidrule(lr){8-9}
Repairer & Base & $N_{\mathrm{mod}}$ & Before & After & Before & After & Before & After \\
\midrule
\ClaudeCode{} + Claude & \texttt{self} & 26 & 0.669 & 0.682 \dup{+0.013} & 0.548 & 0.596 \dup{+0.048} & 0.683 & 0.694 \dup{+0.011} \\
\ClaudeCode{} + DeepSeek & \texttt{self} & 41 & 0.591 & 0.597 \dup{+0.006} & 0.508 & 0.522 \dup{+0.015} & 0.625 & 0.627 \dup{+0.002} \\
\ClaudeCode{} + GLM & \texttt{self} & 73 & 0.550 & 0.556 \dup{+0.006} & 0.555 & 0.563 \dup{+0.008} & 0.604 & 0.608 \dup{+0.004} \\
\Codex{} + GPT & \texttt{self} & 46 & 0.615 & 0.615 \dzr{0.000} & 0.599 & 0.599 \dzr{0.000} & 0.685 & 0.691 \dup{+0.005} \\
\Codex{} + DeepSeek & \texttt{self} & 32 & 0.570 & 0.577 \dup{+0.007} & 0.516 & 0.536 \dup{+0.020} & 0.594 & 0.596 \dup{+0.002} \\
\Codex{} + GLM & \texttt{self} & 37 & 0.423 & 0.434 \dup{+0.011} & 0.420 & 0.448 \dup{+0.028} & 0.433 & 0.451 \dup{+0.017} \\
\midrule
\ClaudeCode{} + Claude & CC + GLM & 62 & 0.550 & 0.566 \dup{+0.016} & 0.492 & 0.516 \dup{+0.024} & 0.604 & 0.616 \dup{+0.012} \\
\Codex{} + GPT & CC + GLM & 68 & 0.550 & 0.562 \dup{+0.012} & 0.516 & 0.533 \dup{+0.017} & 0.604 & 0.608 \dup{+0.004} \\
\Codex{} + DeepSeek & CC + GLM & 43 & 0.550 & 0.555 \dup{+0.005} & 0.491 & 0.503 \dup{+0.012} & 0.604 & 0.606 \dup{+0.002} \\
\bottomrule
\end{tabular}}
\end{table}

\begin{figure}[t]
\centering
\includegraphics[width=\textwidth]{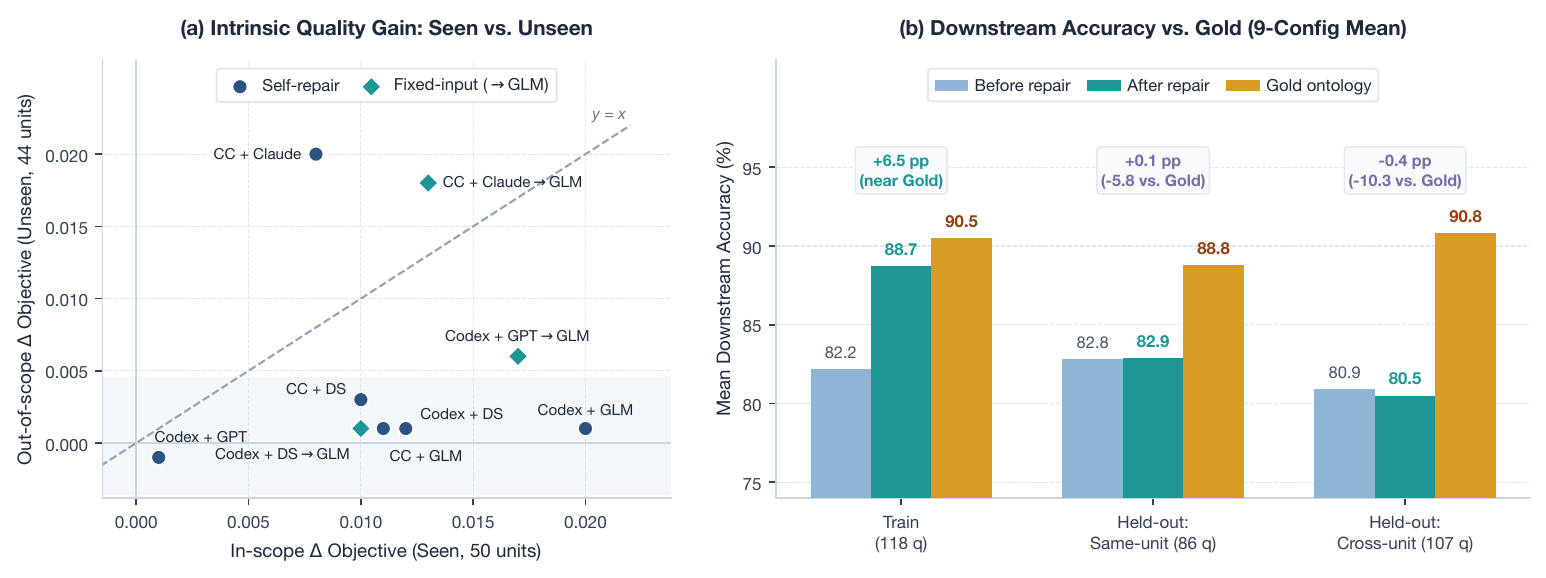}
\caption{\Tthree{} summary across all nine repair configurations: (a)~per-configuration intrinsic objective score gain on in-scope (seen) versus out-of-scope (unseen) units; (b)~nine-configuration mean downstream accuracy before repair, after repair, and under \gold{} across Train, Same-unit, and Cross-unit splits.}
\label{fig:t3leak}
\end{figure}

\paragraph{Repair improves intrinsic quality mostly on in-scope units} As shown in Table~\ref{tab:t3repair} and Figure~\ref{fig:t3leak}(a), given unlimited time, per-dataset lake access, and solver reasoning notes, agents make genuine structural edits rather than text-only patches: almost all edited units include non-description structural updates (plus four newly constructed units missing from \Tone{}). Across all nine configurations, eight improve their eleven-metric objective score and all nine improve on both subjective judges independently (config-level $\rho = 0.983$; per-judge and per-source breakdown in Appendix~\ref{app:t3detail}), led by file parse correctness, semantic joins, attribute semantics, and conditional mappings. However, separating the 50 in-scope units (seen in training feedback) from the 44 unseen out-of-scope units reveals a sharp localization effect: seven of nine configurations cluster near zero out-of-scope gain (median $+0.001$ unseen vs.\ $+0.011$ seen), with only \ClaudeCode{} + Claude Opus 5.5 generalizing structural edits across unseen units. Overall, even the strongest repairers close only a small fraction of the remaining gap to gold.

\begin{table}[t]
\centering
\caption{Downstream \Tthree{} accuracy (\%) before and after leakage-free repair on Train (118 questions) and Held-out (86 same-unit, 107 cross-unit, 193 overall). $^*$ denotes McNemar $p < 0.05$.}
\label{tab:t3down}
\small
\setlength{\tabcolsep}{4.0pt}
\resizebox{\textwidth}{!}{%
\begin{tabular}{l l r l r l r l r l}
\toprule
 & & \multicolumn{2}{c}{\textbf{Train}} & \multicolumn{6}{c}{\textbf{Held-out}} \\
\cmidrule(lr){3-4}\cmidrule(lr){5-10}
 & & & & \multicolumn{2}{c}{Same-unit} & \multicolumn{2}{c}{Cross-unit} & \multicolumn{2}{c}{Overall} \\
\cmidrule(lr){5-6}\cmidrule(lr){7-8}\cmidrule(lr){9-10}
Repairer & Base & Before & After & Before & After & Before & After & Before & After \\
\midrule
CC + Claude & \texttt{self} & 87.3 & 88.1 \dup{+0.8} & 90.7 & 86.0 \ddn{-4.7} & 86.9 & 86.0 \ddn{-0.9} & 88.6 & 86.0 \ddn{-2.6} \\
CC + DeepSeek & \texttt{self} & 81.4 & 89.8 \dup{+8.5}$^*$ & 81.4 & 84.9 \dup{+3.5} & 77.6 & 77.6 \dzr{0.0} & 79.3 & 80.8 \dup{+1.6} \\
CC + GLM & \texttt{self} & 82.2 & 89.0 \dup{+6.8} & 82.6 & 82.6 \dzr{0.0} & 81.3 & 78.5 \ddn{-2.8} & 81.9 & 80.3 \ddn{-1.6} \\
\Codex{} + GPT & \texttt{self} & 83.9 & 93.2 \dup{+9.3}$^*$ & 84.9 & 87.2 \dup{+2.3} & 84.1 & 86.0 \dup{+1.9} & 84.5 & 86.5 \dup{+2.1} \\
\Codex{} + DeepSeek & \texttt{self} & 81.4 & 90.7 \dup{+9.3}$^*$ & 80.2 & 84.9 \dup{+4.7} & 77.6 & 79.4 \dup{+1.9} & 78.8 & 81.9 \dup{+3.1} \\
\Codex{} + GLM & \texttt{self} & 77.1 & 79.7 \dup{+2.5} & 77.9 & 77.9 \dzr{0.0} & 76.6 & 74.8 \ddn{-1.9} & 77.2 & 76.2 \ddn{-1.0} \\
\midrule
CC + Claude & CC + GLM & 82.2 & 86.4 \dup{+4.2} & 82.6 & 80.2 \ddn{-2.3} & 81.3 & 80.4 \ddn{-0.9} & 81.9 & 80.3 \ddn{-1.6} \\
\Codex{} + GPT & CC + GLM & 82.2 & 90.7 \dup{+8.5}$^*$ & 82.6 & 81.4 \ddn{-1.2} & 81.3 & 80.4 \ddn{-0.9} & 81.9 & 80.8 \ddn{-1.0} \\
\Codex{} + DeepSeek & CC + GLM & 82.2 & 90.7 \dup{+8.5}$^*$ & 82.6 & 81.4 \ddn{-1.2} & 81.3 & 81.3 \dzr{0.0} & 81.9 & 81.3 \ddn{-0.5} \\
\bottomrule
\end{tabular}}
\end{table}

\paragraph{Downstream gains close the gap on Train, but stall on Held-out} Downstream re-evaluation (Table~\ref{tab:t3down} and Figure~\ref{fig:t3leak}b) mirrors this locality. On the training split, leakage-free repair reliably recovers 40\% to 73\% of previously failed questions: every configuration improves (five of nine significantly), lifting the nine-configuration mean from 82.2\% to 88.7\% ($+6.5$\,pp) and nearly closing the gap to \gold{} (90.5\%). In sharp contrast, held-out generalization stalls across both held-out splits, exposing three bottlenecks:
(i)~\emph{Same-unit asymmetry.} On unseen questions sharing tables with training failures, self-repair yields modest positive shifts on edited units (led by \Codex{} + DeepSeek, \ClaudeCode{} + DeepSeek, and \Codex{} + GPT), whereas fixed-input repair of the weaker \ClaudeCode{} + GLM base fails to transfer despite larger intrinsic gains; averaged across all nine configurations, same-unit accuracy stays flat (82.8\% to 82.9\%, still 5.8\,pp below \gold{}).
(ii)~\emph{Zero cross-unit transfer.} Although repairers proactively edit nearly half of unseen cross-unit databases, cross-unit accuracy drifts slightly negative (80.9\% to 80.5\%, 10.3\,pp below \gold{}), because domain-specific failures on seen databases rarely predict distinct schema traps in unseen databases.
(iii)~\emph{Rerun-noise ceiling.} Across unchanged held-out units, stochastic solver reruns produce an empirical $\pm 4.4$\,pp 95\% noise band on the combined held-out split; all nine overall held-out shifts fall strictly inside this band (zero of nine significant), and every repaired ontology still trails \gold{} by 6.7 to 11.4 points.

\paragraph{What structural repairs generalize, and what do not} As reflected in Figure~\ref{fig:t3leak}(a), separating the eleven objective metrics across seen and unseen units clarifies why structural repair transfers unevenly across regimes:
(i)~\emph{Cross-unit transferable (shared format and convention rules).} The only structural gains that carry over meaningfully to unseen databases are recurring physical and format conventions, led by file parse rules (improving on both seen and unseen units) and, for the strongest repairer (\ClaudeCode{} + Claude Opus 5.5), attribute semantics such as units and sentinel conventions. Because these patterns repeat across databases within the same data source, a failure on one unit can trigger valid proactive audits on others.
(ii)~\emph{Same-unit only (database-specific relational structure).} Fixes to semantic joins, entity relations, executable constraints, and derived metrics improve almost exclusively on seen units (dropping to near zero on unseen units). Because join paths, row grains, and business formulas are specific to a database's own tables, repairing them can help unseen queries over those same tables, but cannot predict the distinct schema traps of an unseen database.
(iii)~\emph{Rarely repaired or non-transferable (global conceptual organization).} High-level conceptual structure, including column-to-concept bindings, concept boundaries, and inheritance hierarchies, barely changes on either seen or unseen units: isolated query failures rarely prompt agents to reorganize an existing concept model. Together, these patterns explain why instance-level failure feedback yields localized fixes rather than generalizable ontology improvement.

\section{Conclusion}
\label{sec:conclusion}

We introduced \bench{}, a benchmark of 109 heterogeneous enterprise data units paired with data-verified three-layer gold ontologies and audited downstream analytical tasks covering the full construct (\Tone{}), utilize (\Ttwo{}), and refine (\Tthree{}) lifecycle. Our empirical study reveals a sharp divide between verified and automatically built ontologies: human-verified gold ontologies consistently deliver substantial downstream gains across every tested solver at negligible compute overhead, whereas automatically constructed ontologies still fall short of this value, can actively mislead solvers when physical grounding is imprecise, and receive only localized improvements from feedback-driven repair that rarely generalize to unseen questions or databases.

Looking ahead, closing this gap requires shifting attention from fluent conceptual elaboration in the O layer toward verifiable physical grounding in the S and M layers, including accurate raw-file parsing, minimal grains, high-precision joins, and executable business semantics. Future ontology builders and downstream solvers should also pair structural declarations with calibrated verification confidence so agents treat unverified claims as hypotheses to check rather than authoritative facts, and develop structural repair mechanisms whose gains transfer reliably across unseen queries and domains. We hope \bench{} provides a rigorous foundation for advancing automated enterprise ontology engineering.

\bibliographystyle{plainnat}
\bibliography{refs}

\clearpage
\appendix
\section{Eleven-Metric Breakdown and Subjective Coverage}
\label{app:t1detail}

\begin{table}[h]
\centering
\caption{Per-metric \Tone{} breakdown (valid-output runs, source-equal average) and subjective item coverage (\S\ref{sec:t1metrics}).}
\label{tab:t1detail}
\small
\setlength{\tabcolsep}{3pt}
\resizebox{\textwidth}{!}{%
\begin{tabular}{l l r r r r r r r r r r r c}
\toprule
Builder & LLM & Parse & Grain & Join$_{\text{sem}}$ & Attr. & Met. & Bind. & CMatch & CondM & Rel. & Hier. & Cons. & Cov.\ S / M / O \\
\midrule
\ClaudeCode{} & Claude Opus 5.5 & 0.582 & 0.754 & 0.704 & 0.607 & 0.413 & 0.674 & 0.720 & 0.107 & 0.550 & 0.489 & 0.543 & 0.93 / 0.83 / 0.64 \\
\Codex{} & GPT-6.1-sol & 0.555 & 0.761 & 0.669 & 0.528 & 0.201 & 0.694 & 0.678 & 0.130 & 0.504 & 0.481 & 0.674 & 0.93 / 0.86 / 0.68 \\
\ClaudeCode{} & DeepSeek-V4.1-Flash & 0.443 & 0.736 & 0.653 & 0.400 & 0.441 & 0.658 & 0.674 & 0.025 & 0.480 & 0.482 & 0.465 & 0.93 / 0.78 / 0.62 \\
\Codex{} & DeepSeek-V4.1-Flash & 0.450 & 0.697 & 0.672 & 0.343 & 0.193 & 0.711 & 0.678 & 0.006 & 0.508 & 0.458 & 0.340 & 0.91 / 0.79 / 0.54 \\
\ClaudeCode{} & GLM-5.3-Flash & 0.510 & 0.722 & 0.613 & 0.206 & 0.452 & 0.634 & 0.627 & 0.006 & 0.447 & 0.465 & 0.466 & 0.89 / 0.80 / 0.56 \\
\Codex{} & GLM-5.3-Flash & 0.428 & 0.689 & 0.621 & 0.186 & 0.362 & 0.626 & 0.593 & 0.007 & 0.420 & 0.446 & 0.262 & 0.74 / 0.80 / 0.40 \\
\midrule
\AO{} & GPT-6.1-sol & 0.437 & 0.296 & 0.429 & 0.000 & 0.000 & 0.550 & 0.538 & 0.000 & 0.252 & 0.000 & 0.000 & 0.82 / 0.78 / 0.42 \\
\AO{} & GLM-5.3-Flash & 0.432 & 0.288 & 0.410 & 0.000 & 0.000 & 0.549 & 0.540 & 0.000 & 0.245 & 0.000 & 0.000 & 0.77 / 0.79 / 0.42 \\
\AO{} & DeepSeek-V4.1-Flash & 0.438 & 0.276 & 0.399 & 0.000 & 0.000 & 0.549 & 0.536 & 0.000 & 0.231 & 0.000 & 0.000 & 0.77 / 0.79 / 0.42 \\
\midrule
\OGDA{} & GPT-6.1-sol & 0.474 & 0.586 & 0.565 & 0.000 & 0.000 & 0.596 & 0.544 & 0.000 & 0.263 & 0.000 & 0.000 & 0.86 / 0.69 / 0.39 \\
\OGDA{} & GLM-5.3-Flash & 0.457 & 0.631 & 0.559 & 0.000 & 0.000 & 0.622 & 0.581 & 0.000 & 0.336 & 0.000 & 0.000 & 0.85 / 0.73 / 0.42 \\
\OGDA{} & DeepSeek-V4.1-Flash & 0.463 & 0.609 & 0.552 & 0.000 & 0.000 & 0.606 & 0.573 & 0.000 & 0.286 & 0.000 & 0.000 & 0.85 / 0.69 / 0.40 \\
\bottomrule
\end{tabular}}
\end{table}

\section{Per-Source \Tone{} Objective and Subjective Breakdown}
\label{app:t1persource}

\subsection{Per-Source Objective Breakdown}
Tables~\ref{tab:t1obj_bifa} and~\ref{tab:t1obj_relkr} report the eleven objective metrics (over valid-output runs; `-` marks non-applicable parse checks on clean relational sources), together with the valid-outputs overall objective score (\emph{Valid}) and the all-runs score (\emph{Avg.}, failed runs scored 0, matching Table~\ref{tab:t1}).

\begin{table}[htbp]
\centering
\caption{Per-source eleven-metric objective breakdown on BI-Bench and FDABench (columns as in Table~\ref{tab:t1detail}; Valid: valid-output runs only; Avg.: all runs with failed runs scored 0).}
\label{tab:t1obj_bifa}
\small
\setlength{\tabcolsep}{3pt}
\resizebox{\textwidth}{!}{%
\begin{tabular}{l l rrrrr rrr rrr rr}
\toprule
& & \multicolumn{5}{c}{S layer} & \multicolumn{3}{c}{M layer} & \multicolumn{3}{c}{O layer} & \multicolumn{2}{c}{Overall} \\
\cmidrule(lr){3-7}\cmidrule(lr){8-10}\cmidrule(lr){11-13}\cmidrule(lr){14-15}
Harness & LLM & Parse & Grain & Join$_{\text{sem}}$ & Attr. & Met. & Bind. & CMatch & CondM & Rel. & Hier. & Cons. & Valid & Avg. \\
\midrule
\multicolumn{15}{l}{BI-Bench (83 units)} \\
\midrule
\multirow{3}{*}{\ClaudeCode{}} & Claude Opus 5.5 & 0.843 & 0.871 & 0.768 & 0.660 & 0.585 & 0.790 & 0.818 & 0.062 & 0.642 & 0.649 & 0.638 & 0.703 & 0.695 \\
 & DeepSeek-V4.1-Flash & 0.732 & 0.810 & 0.715 & 0.410 & 0.511 & 0.703 & 0.741 & 0.101 & 0.555 & 0.599 & 0.534 & 0.619 & 0.619 \\
 & GLM-5.3-Flash & 0.814 & 0.782 & 0.675 & 0.228 & 0.501 & 0.689 & 0.706 & 0.025 & 0.495 & 0.570 & 0.473 & 0.584 & 0.577 \\
\midrule
\multirow{3}{*}{\Codex{}} & GPT-6.1-sol & 0.850 & 0.796 & 0.700 & 0.540 & 0.374 & 0.731 & 0.742 & 0.119 & 0.558 & 0.593 & 0.627 & 0.637 & 0.637 \\
 & DeepSeek-V4.1-Flash & 0.726 & 0.786 & 0.690 & 0.371 & 0.390 & 0.723 & 0.736 & 0.024 & 0.523 & 0.570 & 0.451 & 0.589 & 0.589 \\
 & GLM-5.3-Flash & 0.716 & 0.734 & 0.686 & 0.233 & 0.344 & 0.655 & 0.672 & 0.027 & 0.458 & 0.493 & 0.311 & 0.522 & 0.459 \\
\midrule
\multirow{3}{*}{\AO{}} & GPT-6.1-sol & 0.729 & 0.228 & 0.363 & 0.000 & 0.000 & 0.528 & 0.601 & 0.000 & 0.191 & 0.000 & 0.000 & 0.283 & 0.279 \\
 & DeepSeek-V4.1-Flash & 0.731 & 0.214 & 0.331 & 0.000 & 0.000 & 0.524 & 0.599 & 0.000 & 0.181 & 0.000 & 0.000 & 0.277 & 0.277 \\
 & GLM-5.3-Flash & 0.730 & 0.218 & 0.345 & 0.000 & 0.000 & 0.524 & 0.599 & 0.000 & 0.188 & 0.000 & 0.000 & 0.279 & 0.279 \\
\midrule
\multirow{3}{*}{\OGDA{}} & GPT-6.1-sol & 0.774 & 0.642 & 0.528 & 0.000 & 0.000 & 0.621 & 0.636 & 0.000 & 0.288 & 0.000 & 0.000 & 0.357 & 0.357 \\
 & DeepSeek-V4.1-Flash & 0.778 & 0.707 & 0.562 & 0.000 & 0.000 & 0.621 & 0.651 & 0.000 & 0.315 & 0.000 & 0.000 & 0.369 & 0.369 \\
 & GLM-5.3-Flash & 0.769 & 0.685 & 0.525 & 0.000 & 0.000 & 0.646 & 0.673 & 0.000 & 0.346 & 0.000 & 0.000 & 0.376 & 0.376 \\
\midrule\midrule
\multicolumn{15}{l}{FDABench (10 units)} \\
\midrule
\multirow{3}{*}{\ClaudeCode{}} & Claude Opus 5.5 & - & 0.914 & 0.958 & 0.566 & 0.400 & 0.813 & 0.843 & 0.167 & 0.714 & 0.482 & 0.674 & 0.712 & 0.712 \\
 & DeepSeek-V4.1-Flash & - & 0.820 & 0.857 & 0.307 & 0.450 & 0.795 & 0.769 & 0.000 & 0.525 & 0.392 & 0.453 & 0.580 & 0.580 \\
 & GLM-5.3-Flash & - & 0.857 & 0.746 & 0.066 & 0.600 & 0.772 & 0.725 & 0.000 & 0.497 & 0.445 & 0.557 & 0.558 & 0.558 \\
\midrule
\multirow{3}{*}{\Codex{}} & GPT-6.1-sol & - & 0.844 & 0.868 & 0.513 & 0.428 & 0.755 & 0.748 & 0.178 & 0.588 & 0.522 & 0.670 & 0.662 & 0.662 \\
 & DeepSeek-V4.1-Flash & - & 0.811 & 0.898 & 0.363 & 0.167 & 0.877 & 0.869 & 0.000 & 0.705 & 0.420 & 0.566 & 0.648 & 0.648 \\
 & GLM-5.3-Flash & - & 0.818 & 0.764 & 0.083 & 1.000 & 0.715 & 0.640 & 0.000 & 0.481 & 0.383 & 0.418 & 0.515 & 0.309 \\
\midrule
\multirow{3}{*}{\AO{}} & GPT-6.1-sol & - & 0.330 & 0.510 & 0.000 & 0.000 & 0.685 & 0.657 & 0.000 & 0.338 & 0.000 & 0.000 & 0.316 & 0.316 \\
 & DeepSeek-V4.1-Flash & - & 0.294 & 0.459 & 0.000 & 0.000 & 0.683 & 0.652 & 0.000 & 0.275 & 0.000 & 0.000 & 0.299 & 0.299 \\
 & GLM-5.3-Flash & - & 0.304 & 0.457 & 0.000 & 0.000 & 0.683 & 0.669 & 0.000 & 0.319 & 0.000 & 0.000 & 0.306 & 0.306 \\
\midrule
\multirow{3}{*}{\OGDA{}} & GPT-6.1-sol & - & 0.488 & 0.752 & 0.000 & 0.000 & 0.719 & 0.609 & 0.000 & 0.340 & 0.000 & 0.000 & 0.348 & 0.348 \\
 & DeepSeek-V4.1-Flash & - & 0.571 & 0.734 & 0.000 & 0.000 & 0.728 & 0.652 & 0.000 & 0.393 & 0.000 & 0.000 & 0.368 & 0.368 \\
 & GLM-5.3-Flash & - & 0.637 & 0.738 & 0.000 & 0.000 & 0.763 & 0.678 & 0.000 & 0.399 & 0.000 & 0.000 & 0.385 & 0.385 \\
\bottomrule
\end{tabular}}
\end{table}

\begin{table}[htbp]
\centering
\caption{Per-source eleven-metric objective breakdown on RelBench and KramaBench.}
\label{tab:t1obj_relkr}
\small
\setlength{\tabcolsep}{3pt}
\resizebox{\textwidth}{!}{%
\begin{tabular}{l l rrrrr rrr rrr rr}
\toprule
& & \multicolumn{5}{c}{S layer} & \multicolumn{3}{c}{M layer} & \multicolumn{3}{c}{O layer} & \multicolumn{2}{c}{Overall} \\
\cmidrule(lr){3-7}\cmidrule(lr){8-10}\cmidrule(lr){11-13}\cmidrule(lr){14-15}
Harness & LLM & Parse & Grain & Join$_{\text{sem}}$ & Attr. & Met. & Bind. & CMatch & CondM & Rel. & Hier. & Cons. & Valid & Avg. \\
\midrule
\multicolumn{15}{l}{RelBench (10 units)} \\
\midrule
\multirow{3}{*}{\ClaudeCode{}} & Claude Opus 5.5 & - & 0.917 & 0.980 & 0.578 & 0.483 & 0.798 & 0.858 & 0.200 & 0.702 & 0.685 & 0.429 & 0.696 & 0.696 \\
 & DeepSeek-V4.1-Flash & - & 0.910 & 0.970 & 0.500 & 0.578 & 0.797 & 0.874 & 0.000 & 0.721 & 0.725 & 0.448 & 0.707 & 0.707 \\
 & GLM-5.3-Flash & - & 0.917 & 0.975 & 0.261 & 0.539 & 0.832 & 0.835 & 0.000 & 0.703 & 0.749 & 0.473 & 0.681 & 0.681 \\
\midrule
\multirow{3}{*}{\Codex{}} & GPT-6.1-sol & - & 0.900 & 0.960 & 0.512 & 0.000 & 0.845 & 0.865 & 0.222 & 0.737 & 0.677 & 0.859 & 0.715 & 0.715 \\
 & DeepSeek-V4.1-Flash & - & 0.933 & 0.964 & 0.198 & 0.125 & 0.868 & 0.849 & 0.000 & 0.732 & 0.737 & 0.256 & 0.629 & 0.629 \\
 & GLM-5.3-Flash & - & 0.929 & 0.969 & 0.130 & 0.104 & 0.837 & 0.832 & 0.000 & 0.683 & 0.809 & 0.237 & 0.628 & 0.440 \\
\midrule
\multirow{3}{*}{\AO{}} & GPT-6.1-sol & - & 0.563 & 0.813 & 0.000 & 0.000 & 0.774 & 0.730 & 0.000 & 0.479 & 0.000 & 0.000 & 0.390 & 0.390 \\
 & DeepSeek-V4.1-Flash & - & 0.530 & 0.775 & 0.000 & 0.000 & 0.776 & 0.730 & 0.000 & 0.466 & 0.000 & 0.000 & 0.383 & 0.383 \\
 & GLM-5.3-Flash & - & 0.563 & 0.809 & 0.000 & 0.000 & 0.774 & 0.730 & 0.000 & 0.475 & 0.000 & 0.000 & 0.389 & 0.389 \\
\midrule
\multirow{3}{*}{\OGDA{}} & GPT-6.1-sol & - & 0.823 & 0.974 & 0.000 & 0.000 & 0.686 & 0.696 & 0.000 & 0.373 & 0.000 & 0.000 & 0.397 & 0.397 \\
 & DeepSeek-V4.1-Flash & - & 0.774 & 0.908 & 0.000 & 0.000 & 0.671 & 0.646 & 0.000 & 0.368 & 0.000 & 0.000 & 0.375 & 0.375 \\
 & GLM-5.3-Flash & - & 0.867 & 0.972 & 0.000 & 0.000 & 0.751 & 0.770 & 0.000 & 0.547 & 0.000 & 0.000 & 0.436 & 0.436 \\
\midrule\midrule
\multicolumn{15}{l}{KramaBench (6 units)} \\
\midrule
\multirow{3}{*}{\ClaudeCode{}} & Claude Opus 5.5 & 0.322 & 0.314 & 0.111 & 0.623 & 0.185 & 0.297 & 0.360 & 0.000 & 0.142 & 0.141 & 0.431 & 0.250 & 0.250 \\
 & DeepSeek-V4.1-Flash & 0.154 & 0.404 & 0.070 & 0.384 & 0.224 & 0.339 & 0.313 & 0.000 & 0.118 & 0.211 & 0.428 & 0.233 & 0.233 \\
 & GLM-5.3-Flash & 0.205 & 0.334 & 0.055 & 0.267 & 0.168 & 0.244 & 0.243 & 0.000 & 0.091 & 0.095 & 0.358 & 0.180 & 0.180 \\
\midrule
\multirow{3}{*}{\Codex{}} & GPT-6.1-sol & 0.261 & 0.502 & 0.148 & 0.549 & 0.000 & 0.444 & 0.359 & 0.000 & 0.131 & 0.133 & 0.541 & 0.270 & 0.270 \\
 & DeepSeek-V4.1-Flash & 0.173 & 0.258 & 0.134 & 0.441 & 0.089 & 0.375 & 0.257 & 0.000 & 0.074 & 0.105 & 0.086 & 0.167 & 0.167 \\
 & GLM-5.3-Flash & 0.141 & 0.277 & 0.064 & 0.296 & 0.000 & 0.296 & 0.229 & 0.000 & 0.059 & 0.100 & 0.080 & 0.134 & 0.134 \\
\midrule
\multirow{3}{*}{\AO{}} & GPT-6.1-sol & 0.145 & 0.065 & 0.030 & 0.000 & 0.000 & 0.213 & 0.162 & 0.000 & 0.000 & 0.000 & 0.000 & 0.058 & 0.048 \\
 & DeepSeek-V4.1-Flash & 0.145 & 0.065 & 0.030 & 0.000 & 0.000 & 0.213 & 0.162 & 0.000 & 0.000 & 0.000 & 0.000 & 0.058 & 0.048 \\
 & GLM-5.3-Flash & 0.134 & 0.065 & 0.030 & 0.000 & 0.000 & 0.213 & 0.162 & 0.000 & 0.000 & 0.000 & 0.000 & 0.057 & 0.048 \\
\midrule
\multirow{3}{*}{\OGDA{}} & GPT-6.1-sol & 0.175 & 0.393 & 0.005 & 0.000 & 0.000 & 0.359 & 0.237 & 0.000 & 0.053 & 0.000 & 0.000 & 0.110 & 0.110 \\
 & DeepSeek-V4.1-Flash & 0.148 & 0.385 & 0.004 & 0.000 & 0.000 & 0.405 & 0.342 & 0.000 & 0.067 & 0.000 & 0.000 & 0.127 & 0.127 \\
 & GLM-5.3-Flash & 0.145 & 0.336 & 0.003 & 0.000 & 0.000 & 0.329 & 0.203 & 0.000 & 0.053 & 0.000 & 0.000 & 0.098 & 0.098 \\
\bottomrule
\end{tabular}}
\end{table}

\subsection{Per-Source Subjective Breakdown (Two-Judge Mean)}
Tables~\ref{tab:t1subj_bifa} and~\ref{tab:t1subj_relkr} report the two-judge mean layered subjective breakdown on each source (averaging DeepSeek-V4.1-Flash and GLM-5.3-Flash): layer scores (S, M, O) and overall \emph{Avg.}\ over all runs (omissions and failed runs scored 0, matching Table~\ref{tab:t1}), alongside \emph{Covered} (non-empty covered items only), item coverage \emph{Cov.\ S/M/O}, and the eight normalized sub-criteria over valid-output runs (S: accuracy, groundedness, completeness; M: role fidelity, disambiguation; O: accuracy, groundedness, completeness). Per-judge scores and inter-judge agreement appear in Appendix~\ref{app:dualjudge}.

\begin{table}[htbp]
\centering
\caption{Per-source two-judge mean subjective breakdown on BI-Bench and FDABench (S, M, O, Avg.\ over all runs; Covered, Cov.\ S/M/O, and criteria over valid-output runs).}
\label{tab:t1subj_bifa}
\small
\setlength{\tabcolsep}{3pt}
\resizebox{\textwidth}{!}{%
\begin{tabular}{l l rrrr r c rrr rr rrr}
\toprule
& & \multicolumn{6}{c}{Layer summary \& coverage} & \multicolumn{3}{c}{S criteria} & \multicolumn{2}{c}{M criteria} & \multicolumn{3}{c}{O criteria} \\
\cmidrule(lr){3-8}\cmidrule(lr){9-11}\cmidrule(lr){12-13}\cmidrule(lr){14-16}
Harness & LLM & S & M & O & Avg. & Covered & Cov.\ S/M/O & acc & grd & cmp & role & dis & acc & grd & cmp \\
\midrule
\multicolumn{16}{l}{BI-Bench (83 units)} \\
\midrule
\multirow{3}{*}{\ClaudeCode{}} & Claude Opus 5.5 & 0.716 & 0.707 & 0.637 & 0.693 & 0.815 & 0.92/0.85/0.80 & 0.809 & 0.801 & 0.565 & 0.717 & 0.750 & 0.678 & 0.692 & 0.565 \\
 & DeepSeek-V4.1-Flash & 0.676 & 0.623 & 0.580 & 0.632 & 0.798 & 0.88/0.77/0.73 & 0.739 & 0.758 & 0.529 & 0.627 & 0.650 & 0.604 & 0.623 & 0.513 \\
 & GLM-5.3-Flash & 0.674 & 0.625 & 0.524 & 0.613 & 0.802 & 0.88/0.75/0.65 & 0.738 & 0.769 & 0.515 & 0.628 & 0.653 & 0.549 & 0.555 & 0.469 \\
\midrule
\multirow{3}{*}{\Codex{}} & GPT-6.1-sol & 0.714 & 0.757 & 0.625 & 0.706 & 0.810 & 0.93/0.89/0.78 & 0.784 & 0.872 & 0.487 & 0.760 & 0.791 & 0.645 & 0.693 & 0.538 \\
 & DeepSeek-V4.1-Flash & 0.663 & 0.656 & 0.474 & 0.603 & 0.759 & 0.91/0.82/0.64 & 0.718 & 0.832 & 0.439 & 0.653 & 0.691 & 0.480 & 0.557 & 0.386 \\
 & GLM-5.3-Flash & 0.505 & 0.545 & 0.321 & 0.461 & 0.762 & 0.79/0.79/0.49 & 0.620 & 0.728 & 0.376 & 0.609 & 0.665 & 0.364 & 0.441 & 0.289 \\
\midrule
\multirow{3}{*}{\AO{}} & GPT-6.1-sol & 0.537 & 0.464 & 0.348 & 0.454 & 0.666 & 0.79/0.76/0.51 & 0.577 & 0.708 & 0.346 & 0.395 & 0.567 & 0.357 & 0.425 & 0.277 \\
 & DeepSeek-V4.1-Flash & 0.489 & 0.453 & 0.335 & 0.430 & 0.635 & 0.75/0.76/0.51 & 0.496 & 0.681 & 0.290 & 0.370 & 0.559 & 0.319 & 0.448 & 0.237 \\
 & GLM-5.3-Flash & 0.495 & 0.457 & 0.346 & 0.437 & 0.648 & 0.75/0.76/0.51 & 0.528 & 0.618 & 0.340 & 0.380 & 0.557 & 0.356 & 0.401 & 0.282 \\
\midrule
\multirow{3}{*}{\OGDA{}} & GPT-6.1-sol & 0.655 & 0.508 & 0.369 & 0.511 & 0.786 & 0.81/0.62/0.48 & 0.695 & 0.754 & 0.517 & 0.490 & 0.526 & 0.366 & 0.458 & 0.282 \\
 & DeepSeek-V4.1-Flash & 0.652 & 0.546 & 0.373 & 0.524 & 0.780 & 0.81/0.68/0.49 & 0.697 & 0.731 & 0.527 & 0.524 & 0.567 & 0.379 & 0.436 & 0.303 \\
 & GLM-5.3-Flash & 0.659 & 0.569 & 0.399 & 0.542 & 0.792 & 0.81/0.70/0.52 & 0.706 & 0.741 & 0.529 & 0.547 & 0.591 & 0.414 & 0.465 & 0.316 \\
\midrule\midrule
\multicolumn{16}{l}{FDABench (10 units)} \\
\midrule
\multirow{3}{*}{\ClaudeCode{}} & Claude Opus 5.5 & 0.764 & 0.890 & 0.564 & 0.740 & 0.823 & 0.99/0.99/0.70 & 0.882 & 0.885 & 0.526 & 0.878 & 0.903 & 0.607 & 0.646 & 0.440 \\
 & DeepSeek-V4.1-Flash & 0.722 & 0.860 & 0.531 & 0.704 & 0.795 & 0.99/0.98/0.68 & 0.846 & 0.860 & 0.459 & 0.831 & 0.890 & 0.574 & 0.586 & 0.433 \\
 & GLM-5.3-Flash & 0.691 & 0.831 & 0.476 & 0.666 & 0.801 & 0.95/0.94/0.63 & 0.809 & 0.826 & 0.438 & 0.826 & 0.837 & 0.524 & 0.520 & 0.385 \\
\midrule
\multirow{3}{*}{\Codex{}} & GPT-6.1-sol & 0.756 & 0.816 & 0.580 & 0.730 & 0.801 & 0.99/0.98/0.74 & 0.890 & 0.952 & 0.428 & 0.839 & 0.878 & 0.608 & 0.672 & 0.461 \\
 & DeepSeek-V4.1-Flash & 0.734 & 0.867 & 0.436 & 0.679 & 0.772 & 0.99/0.97/0.62 & 0.840 & 0.927 & 0.433 & 0.859 & 0.874 & 0.483 & 0.541 & 0.284 \\
 & GLM-5.3-Flash & 0.304 & 0.476 & 0.131 & 0.304 & 0.737 & 0.72/0.94/0.30 & 0.585 & 0.669 & 0.266 & 0.771 & 0.817 & 0.238 & 0.272 & 0.148 \\
\midrule
\multirow{3}{*}{\AO{}} & GPT-6.1-sol & 0.664 & 0.681 & 0.342 & 0.563 & 0.693 & 0.91/0.97/0.50 & 0.740 & 0.862 & 0.390 & 0.608 & 0.755 & 0.353 & 0.439 & 0.235 \\
 & DeepSeek-V4.1-Flash & 0.546 & 0.641 & 0.288 & 0.492 & 0.635 & 0.80/0.97/0.49 & 0.581 & 0.754 & 0.303 & 0.536 & 0.746 & 0.259 & 0.459 & 0.147 \\
 & GLM-5.3-Flash & 0.626 & 0.639 & 0.330 & 0.532 & 0.651 & 0.89/0.97/0.51 & 0.706 & 0.801 & 0.371 & 0.555 & 0.724 & 0.338 & 0.422 & 0.229 \\
\midrule
\multirow{3}{*}{\OGDA{}} & GPT-6.1-sol & 0.766 & 0.748 & 0.293 & 0.602 & 0.782 & 0.94/0.86/0.42 & 0.869 & 0.890 & 0.539 & 0.724 & 0.772 & 0.299 & 0.395 & 0.184 \\
 & DeepSeek-V4.1-Flash & 0.745 & 0.774 & 0.319 & 0.612 & 0.781 & 0.94/0.90/0.45 & 0.830 & 0.845 & 0.558 & 0.753 & 0.795 & 0.331 & 0.420 & 0.205 \\
 & GLM-5.3-Flash & 0.751 & 0.817 & 0.337 & 0.635 & 0.802 & 0.94/0.93/0.46 & 0.844 & 0.864 & 0.544 & 0.813 & 0.820 & 0.356 & 0.404 & 0.252 \\
\bottomrule
\end{tabular}}
\end{table}

\begin{table}[htbp]
\centering
\caption{Per-source two-judge mean subjective breakdown on RelBench and KramaBench.}
\label{tab:t1subj_relkr}
\small
\setlength{\tabcolsep}{3pt}
\resizebox{\textwidth}{!}{%
\begin{tabular}{l l rrrr r c rrr rr rrr}
\toprule
& & \multicolumn{6}{c}{Layer summary \& coverage} & \multicolumn{3}{c}{S criteria} & \multicolumn{2}{c}{M criteria} & \multicolumn{3}{c}{O criteria} \\
\cmidrule(lr){3-8}\cmidrule(lr){9-11}\cmidrule(lr){12-13}\cmidrule(lr){14-16}
Harness & LLM & S & M & O & Avg. & Covered & Cov.\ S/M/O & acc & grd & cmp & role & dis & acc & grd & cmp \\
\midrule
\multicolumn{16}{l}{RelBench (10 units)} \\
\midrule
\multirow{3}{*}{\ClaudeCode{}} & Claude Opus 5.5 & 0.755 & 0.790 & 0.606 & 0.717 & 0.826 & 0.98/0.87/0.77 & 0.829 & 0.896 & 0.540 & 0.770 & 0.810 & 0.652 & 0.693 & 0.474 \\
 & DeepSeek-V4.1-Flash & 0.667 & 0.735 & 0.590 & 0.664 & 0.762 & 0.98/0.87/0.80 & 0.748 & 0.802 & 0.452 & 0.743 & 0.726 & 0.628 & 0.706 & 0.436 \\
 & GLM-5.3-Flash & 0.739 & 0.803 & 0.534 & 0.692 & 0.793 & 0.98/0.95/0.70 & 0.803 & 0.886 & 0.528 & 0.801 & 0.806 & 0.566 & 0.619 & 0.419 \\
\midrule
\multirow{3}{*}{\Codex{}} & GPT-6.1-sol & 0.695 & 0.849 & 0.621 & 0.722 & 0.778 & 0.98/0.96/0.84 & 0.754 & 0.926 & 0.404 & 0.816 & 0.883 & 0.643 & 0.759 & 0.460 \\
 & DeepSeek-V4.1-Flash & 0.693 & 0.841 & 0.500 & 0.678 & 0.761 & 0.99/0.96/0.71 & 0.749 & 0.922 & 0.408 & 0.812 & 0.870 & 0.512 & 0.640 & 0.349 \\
 & GLM-5.3-Flash & 0.420 & 0.474 & 0.316 & 0.403 & 0.692 & 0.89/0.90/0.65 & 0.641 & 0.826 & 0.330 & 0.673 & 0.682 & 0.470 & 0.598 & 0.285 \\
\midrule
\multirow{3}{*}{\AO{}} & GPT-6.1-sol & 0.578 & 0.647 & 0.351 & 0.525 & 0.645 & 0.90/0.96/0.57 & 0.614 & 0.801 & 0.318 & 0.563 & 0.731 & 0.360 & 0.485 & 0.208 \\
 & DeepSeek-V4.1-Flash & 0.511 & 0.602 & 0.340 & 0.484 & 0.606 & 0.86/0.96/0.57 & 0.532 & 0.730 & 0.270 & 0.521 & 0.684 & 0.330 & 0.507 & 0.182 \\
 & GLM-5.3-Flash & 0.445 & 0.660 & 0.375 & 0.493 & 0.643 & 0.78/0.96/0.57 & 0.478 & 0.583 & 0.276 & 0.584 & 0.736 & 0.399 & 0.482 & 0.243 \\
\midrule
\multirow{3}{*}{\OGDA{}} & GPT-6.1-sol & 0.692 & 0.698 & 0.360 & 0.583 & 0.771 & 0.92/0.83/0.51 & 0.733 & 0.867 & 0.476 & 0.664 & 0.732 & 0.359 & 0.501 & 0.220 \\
 & DeepSeek-V4.1-Flash & 0.650 & 0.663 & 0.291 & 0.535 & 0.739 & 0.92/0.79/0.44 & 0.694 & 0.778 & 0.477 & 0.656 & 0.670 & 0.298 & 0.398 & 0.179 \\
 & GLM-5.3-Flash & 0.706 & 0.740 & 0.427 & 0.624 & 0.784 & 0.92/0.85/0.59 & 0.765 & 0.845 & 0.508 & 0.723 & 0.756 & 0.462 & 0.543 & 0.277 \\
\midrule\midrule
\multicolumn{16}{l}{KramaBench (6 units)} \\
\midrule
\multirow{3}{*}{\ClaudeCode{}} & Claude Opus 5.5 & 0.545 & 0.488 & 0.246 & 0.426 & 0.736 & 0.83/0.60/0.30 & 0.595 & 0.656 & 0.384 & 0.482 & 0.494 & 0.259 & 0.267 & 0.212 \\
 & DeepSeek-V4.1-Flash & 0.489 & 0.399 & 0.215 & 0.368 & 0.689 & 0.85/0.52/0.27 & 0.530 & 0.589 & 0.347 & 0.386 & 0.412 & 0.220 & 0.241 & 0.184 \\
 & GLM-5.3-Flash & 0.490 & 0.407 & 0.193 & 0.363 & 0.737 & 0.77/0.54/0.25 & 0.519 & 0.598 & 0.352 & 0.395 & 0.419 & 0.190 & 0.217 & 0.173 \\
\midrule
\multirow{3}{*}{\Codex{}} & GPT-6.1-sol & 0.490 & 0.458 & 0.236 & 0.395 & 0.664 & 0.82/0.59/0.35 & 0.532 & 0.624 & 0.314 & 0.437 & 0.479 & 0.236 & 0.285 & 0.187 \\
 & DeepSeek-V4.1-Flash & 0.436 & 0.322 & 0.129 & 0.296 & 0.630 & 0.77/0.42/0.19 & 0.451 & 0.579 & 0.278 & 0.303 & 0.342 & 0.128 & 0.161 & 0.099 \\
 & GLM-5.3-Flash & 0.309 & 0.409 & 0.086 & 0.268 & 0.604 & 0.54/0.59/0.15 & 0.312 & 0.438 & 0.178 & 0.388 & 0.430 & 0.082 & 0.131 & 0.047 \\
\midrule
\multirow{3}{*}{\AO{}} & GPT-6.1-sol & 0.285 & 0.224 & 0.070 & 0.193 & 0.587 & 0.67/0.45/0.11 & 0.356 & 0.478 & 0.192 & 0.211 & 0.328 & 0.085 & 0.097 & 0.071 \\
 & DeepSeek-V4.1-Flash & 0.273 & 0.193 & 0.068 & 0.178 & 0.562 & 0.66/0.45/0.11 & 0.320 & 0.493 & 0.169 & 0.179 & 0.285 & 0.082 & 0.096 & 0.067 \\
 & GLM-5.3-Flash & 0.291 & 0.206 & 0.071 & 0.189 & 0.566 & 0.68/0.46/0.11 & 0.360 & 0.484 & 0.205 & 0.198 & 0.297 & 0.088 & 0.097 & 0.069 \\
\midrule
\multirow{3}{*}{\OGDA{}} & GPT-6.1-sol & 0.501 & 0.327 & 0.089 & 0.306 & 0.643 & 0.77/0.44/0.14 & 0.500 & 0.636 & 0.368 & 0.307 & 0.346 & 0.084 & 0.123 & 0.061 \\
 & DeepSeek-V4.1-Flash & 0.495 & 0.276 & 0.161 & 0.311 & 0.700 & 0.73/0.38/0.21 & 0.497 & 0.611 & 0.378 & 0.258 & 0.294 & 0.171 & 0.182 & 0.129 \\
 & GLM-5.3-Flash & 0.471 & 0.309 & 0.099 & 0.293 & 0.656 & 0.71/0.43/0.13 & 0.484 & 0.570 & 0.359 & 0.279 & 0.340 & 0.101 & 0.118 & 0.080 \\
\bottomrule
\end{tabular}}
\end{table}

\clearpage
\section{Dual-Judge Subjective Breakdown and Agreement}
\label{app:dualjudge}

To ensure that our layered subjective evaluation is neither judge-specific nor subject to vendor self-preference, we score all 6{,}360 evaluation items across all 1{,}308 benchmark runs independently with two cross-vendor judges: DeepSeek-V4.1-Flash and GLM-5.3-Flash. Table~\ref{tab:dualjudge} reports each judge separately alongside the two-judge mean reported in the main text, and Table~\ref{tab:dualjudge_agree} summarizes inter-judge statistical agreement at both configuration and run levels.

\begin{table}[h]
\centering
\caption{Per-judge subjective scores across all twelve builders (main view; \emph{Cov.}: covered-items conditional quality over valid-output runs).}
\label{tab:dualjudge}
\footnotesize
\setlength{\tabcolsep}{3.4pt}
\resizebox{\textwidth}{!}{%
\begin{tabular}{l l rrrrr rrrrr rr}
\toprule
& & \multicolumn{5}{c}{DeepSeek-V4.1-Flash Judge} & \multicolumn{5}{c}{GLM-5.3-Flash Judge} & \multicolumn{2}{c}{Combined} \\
\cmidrule(lr){3-7}\cmidrule(lr){8-12}\cmidrule(lr){13-14}
Harness & LLM & S & M & O & Avg. & Cov. & S & M & O & Avg. & Cov. & Mean & $\Delta$ (G$-$D) \\
\midrule
\multirow{3}{*}{\ClaudeCode{}} & Claude Opus 5.5 & 0.661 & 0.723 & 0.484 & 0.623 & 0.774 & 0.730 & 0.724 & 0.542 & 0.665 & 0.826 & 0.644 & $+0.042$ \\
 & DeepSeek-V4.1-Flash & 0.596 & 0.654 & 0.452 & 0.567 & 0.729 & 0.681 & 0.662 & 0.506 & 0.617 & 0.793 & 0.592 & $+0.050$ \\
 & GLM-5.3-Flash & 0.615 & 0.663 & 0.405 & 0.561 & 0.753 & 0.682 & 0.678 & 0.459 & 0.607 & 0.813 & 0.584 & $+0.046$ \\
\midrule
\multirow{3}{*}{\Codex{}} & GPT-6.1-sol & 0.625 & 0.734 & 0.478 & 0.612 & 0.728 & 0.702 & 0.736 & 0.553 & 0.664 & 0.798 & 0.638 & $+0.052$ \\
 & DeepSeek-V4.1-Flash & 0.593 & 0.669 & 0.360 & 0.540 & 0.696 & 0.670 & 0.682 & 0.411 & 0.587 & 0.765 & 0.564 & $+0.047$ \\
 & GLM-5.3-Flash & 0.357 & 0.470 & 0.203 & 0.343 & 0.678 & 0.412 & 0.489 & 0.225 & 0.375 & 0.719 & 0.359 & $+0.032$ \\
\midrule
\multirow{3}{*}{\AO{}} & GPT-6.1-sol & 0.488 & 0.492 & 0.260 & 0.413 & 0.619 & 0.545 & 0.522 & 0.296 & 0.454 & 0.676 & 0.434 & $+0.041$ \\
 & DeepSeek-V4.1-Flash & 0.436 & 0.464 & 0.243 & 0.381 & 0.585 & 0.474 & 0.487 & 0.272 & 0.411 & 0.634 & 0.396 & $+0.030$ \\
 & GLM-5.3-Flash & 0.438 & 0.475 & 0.266 & 0.393 & 0.596 & 0.491 & 0.512 & 0.295 & 0.433 & 0.658 & 0.413 & $+0.040$ \\
\midrule
\multirow{3}{*}{\OGDA{}} & GPT-6.1-sol & 0.616 & 0.563 & 0.255 & 0.478 & 0.706 & 0.692 & 0.577 & 0.300 & 0.523 & 0.785 & 0.501 & $+0.045$ \\
 & DeepSeek-V4.1-Flash & 0.609 & 0.561 & 0.269 & 0.480 & 0.724 & 0.661 & 0.569 & 0.303 & 0.511 & 0.776 & 0.495 & $+0.031$ \\
 & GLM-5.3-Flash & 0.615 & 0.608 & 0.293 & 0.505 & 0.727 & 0.678 & 0.610 & 0.339 & 0.542 & 0.791 & 0.524 & $+0.037$ \\
\bottomrule
\end{tabular}}
\end{table}

\begin{table}[h]
\centering
\caption{Inter-judge agreement between DeepSeek-V4.1-Flash and GLM-5.3-Flash across configurations ($n = 12$) and individual benchmark runs.}
\label{tab:dualjudge_agree}
\footnotesize
\setlength{\tabcolsep}{4pt}
\resizebox{\textwidth}{!}{%
\begin{tabular}{l l r r r r r}
\toprule
Granularity & Metric / View & $n$ & Spearman $\rho$ & Kendall $\tau$ & Pearson $r$ & Mean $\Delta$ (G$-$D) \\
\midrule
\multirow{6}{*}{Config-level} & Main overall (\emph{Avg.}) & 12 & 0.9930 & 0.9697 & 0.9986 & $+0.0411$ \\
 & S / M / O layer means & 12 & 0.960 / 1.000 / 0.965 & 0.908 / 1.000 / 0.879 & 0.996 / 0.997 / 0.998 & $+0.064 / +0.014 / +0.044$ \\
 & Strict view (audit-flagged = 0) & 12 & 0.9912 & 0.9692 & 0.9978 & $+0.0375$ \\
 & Valid-output runs only & 12 & 0.9930 & 0.9697 & 0.9981 & $+0.0418$ \\
 & Covered-items conditional quality & 12 & 0.9860 & 0.9394 & 0.9875 & $+0.0599$ \\
 & vs.\ 11-metric Obj.\ (DS / GLM / Mean) & 12 & 0.846 / 0.839 / 0.839 & 0.788 / 0.758 / 0.758 & 0.884 / 0.888 / 0.886 & - \\
\midrule
\multirow{4}{*}{Run-level} & All benchmark runs & 1{,}308 & 0.9795 & - & 0.9841 & $+0.0445$ (MAE 0.047) \\
 & Valid-output runs & 1{,}286 & 0.9785 & - & 0.9818 & $+0.0453$ (MAE 0.048) \\
 & Valid-output covered quality & 1{,}285 & 0.8882 & - & 0.8868 & $+0.0634$ (MAE 0.067) \\
 & Valid-output S / M / O layers & 1{,}286 / 1{,}261 / 1{,}286 & 0.950 / 0.952 / 0.978 & - & 0.966 / 0.964 / 0.977 & $+0.057 / +0.022 / +0.055$ \\
\bottomrule
\end{tabular}}
\end{table}

\paragraph{Rank stability and absence of vendor self-preference} Across the twelve benchmark configurations, the two judges agree on 10 of 12 ranks in the main, strict, and valid-output views ($\rho = 0.9930, \tau = 0.9697, r = 0.9986$ in the main view; only ranks 7 and 8, \OGDA{} with GPT-6.1-sol and DeepSeek-V4.1-Flash, swap by 0.002 on DeepSeek-V4.1-Flash). Although GLM-5.3-Flash is systematically more lenient by $+0.041$ on average (std 0.007), grouping $\Delta = \text{GLM} - \text{DS}$ by generator model family reveals no self-preference bias: GLM-family builders receive the smallest mean offset of $+0.0387$ ($n = 4$; $+0.0567$ on covered quality), below DeepSeek ($+0.0395$, $n = 4$), Claude ($+0.0420$, $n = 1$), and GPT ($+0.0460$, $n = 3$).

\clearpage
\section{Reference Bias Audit}
\label{app:bias}

\begin{table}[h]
\centering
\caption{Data-verifiable S-layer metrics vs.\ O-layer structure, column binding, concept match, and subjective quality (valid-output runs, source-equal average).}
\label{tab:bias1}
\small
\resizebox{\textwidth}{!}{%
\begin{tabular}{l l r r r r r r r r}
\toprule
Builder & LLM & S (data-verifiable) & Parse & Join$_{\text{sem}}$ & Attr. & Met. & O layer & Bind. / CMatch & Subj. \\
\midrule
\ClaudeCode{} & Claude Opus 5.5 & 0.642 & 0.582 & 0.704 & 0.607 & 0.413 & 0.529 & 0.674 / 0.720 & 0.647 \\
\Codex{} & GPT-6.1-sol & 0.561 & 0.555 & 0.669 & 0.528 & 0.201 & 0.555 & 0.694 / 0.678 & 0.638 \\
\ClaudeCode{} & DeepSeek-V4.1-Flash & 0.567 & 0.443 & 0.653 & 0.400 & 0.441 & 0.474 & 0.658 / 0.674 & 0.592 \\
\Codex{} & DeepSeek-V4.1-Flash & 0.504 & 0.450 & 0.672 & 0.343 & 0.193 & 0.434 & 0.711 / 0.678 & 0.564 \\
\ClaudeCode{} & GLM-5.3-Flash & 0.511 & 0.510 & 0.613 & 0.206 & 0.452 & 0.456 & 0.634 / 0.627 & 0.584 \\
\Codex{} & GLM-5.3-Flash & 0.452 & 0.428 & 0.621 & 0.186 & 0.362 & 0.373 & 0.626 / 0.593 & 0.469 \\
\bottomrule
\end{tabular}}
\end{table}

\begin{table}[h]
\centering
\caption{Eleven-metric scores (Obj / S / M / O, unit average, failed = 0) on the 40 human-edited structural units vs.\ the remaining 69 units.}
\label{tab:bias2}
\small
\begin{tabular}{l l l l}
\toprule
Builder & LLM & Edited units ($n=40$) & Other units ($n=69$) \\
\midrule
\ClaudeCode{} & Claude Opus 5.5 & 0.637 / 0.674 / 0.639 / 0.596 & 0.692 / 0.743 / 0.717 / 0.617 \\
\Codex{} & GPT-6.1-sol & 0.595 / 0.613 / 0.599 / 0.571 & 0.644 / 0.646 / 0.687 / 0.599 \\
\ClaudeCode{} & DeepSeek-V4.1-Flash & 0.555 / 0.594 / 0.574 / 0.496 & 0.630 / 0.653 / 0.673 / 0.564 \\
\Codex{} & DeepSeek-V4.1-Flash & 0.542 / 0.545 / 0.605 / 0.476 & 0.594 / 0.601 / 0.671 / 0.510 \\
\ClaudeCode{} & GLM-5.3-Flash & 0.526 / 0.546 / 0.557 / 0.475 & 0.584 / 0.612 / 0.634 / 0.506 \\
\bottomrule
\end{tabular}
\end{table}

\section{Task Prompts}
\label{app:prompts}

\subsection{\Tthree{} Repair Prompt Template}
\label{app:t3prompt}
Each of the nine \Tthree{} repair configurations executes three independent per-dataset sessions (BI-Bench, FDABench Lite, and KramaBench) with no wall-clock timeout and receives the following prompt template (populated dynamically with the dataset's unit list and training-split failure summary):

\begin{quote}\footnotesize\ttfamily\raggedright
You are refining enterprise data ontologies for the dataset based on downstream analytical task failures and direct inspection of the raw data lake.\\[4pt]
\#\# Workspace Layout\\
- ./lake/<unit>/ (read-only): Raw data files for each unit in \{dataset\}.\\
- ./ontology/<unit>/ (read-only): Original initial 3-layer Apache Ossie + EOB ontology for each unit.\\
- ./out/ontology/<unit>/ (writable, pre-seeded with copies of ./ontology/<unit>/): Write all refined ontology YAML files here.\\
- ./feedback/ (read-only): Training-split failure diagnostics (summary.json, units/<unit>.json containing question text, solver\_answer, solver\_notes, expected\_answer, and eval\_detail, plus tables/*.csv for large tables).\\
- ./guide/ (read-only): Format specification, examples, check\_eob.py, and official Ossie validate.py.\\[4pt]
\#\# Your Task\\
1. Diagnose root causes on failed units: read ./feedback/units/<unit>.json, inspect solver\_answer and solver\_notes against expected\_answer, and verify directly against ./lake/<unit>/ and ./ontology/<unit>/ using Python/DuckDB to identify underlying ontology defects (joins, keys, parse rules, grains, units, value codes, sentinels, metrics, bindings, entities, constraints, or misleading ai\_context).\\
2. Generalize beyond failed training questions: check whether each defect pattern recurs in other tables/columns within the unit and across all units in ./ontology/ (including units without training failures).\\
3. Verify edits against raw data and pass both check\_eob.py (0 errors) and official Ossie validate.py (Validation PASSED) on every modified unit.\\[4pt]
\#\# Strict Anti-Overfitting and Formatting Rules\\
1. NO question-specific shortcuts or answer memorization: do NOT copy training questions, reference answers, expected outputs, or question-specific answering recipes into description, ai\_context, or any field.\\
2. Preserve unit-relative data paths (lake/<filename>, never lake/<unit>/<filename>).\\
3. Do not delete valid declarations unless factually wrong or unsupported by ./lake/<unit>/.\\
4. No network access; write only inside ./out/.
\end{quote}

\section{Run Statistics and Cost}
\label{app:cost}

\begin{table}[h]
\centering
\caption{\Tone{} run outcomes and per-unit compute (mean wall-clock minutes and output tokens in thousands per valid run; one \AO{} GPT run failed outright).}
\label{tab:runs}
\footnotesize
\setlength{\tabcolsep}{3.5pt}
\begin{tabular}{l l r r r r r r r r}
\toprule
Builder & LLM & $n$ & ok & flagged & format err. & no output & timeout & mean min & out k \\
\midrule
\ClaudeCode{} & Claude Opus 5.5 & 109 & 90 & 18 & 0 & 1 & 0 & 6.8 & 44.8 \\
\ClaudeCode{} & DeepSeek-V4.1-Flash & 109 & 84 & 25 & 0 & 0 & 0 & 8.8 & 64.6 \\
\ClaudeCode{} & GLM-5.3-Flash & 109 & 95 & 14 & 0 & 0 & 0 & 17.2 & 62.0 \\
\Codex{} & GPT-6.1-sol & 109 & 107 & 2 & 0 & 0 & 0 & 11.1 & 34.1 \\
\Codex{} & DeepSeek-V4.1-Flash & 109 & 108 & 1 & 0 & 0 & 0 & 4.6 & 46.4 \\
\Codex{} & GLM-5.3-Flash & 109 & 90 & 2 & 0 & 17 & 0 & 11.9 & 35.3 \\
\OGDA{} & GPT-6.1-sol & 109 & 109 & 0 & 0 & 0 & 0 & 11.8 & 21.8 \\
\OGDA{} & DeepSeek-V4.1-Flash & 109 & 109 & 0 & 0 & 0 & 0 & 31.1 & 189.5 \\
\OGDA{} & GLM-5.3-Flash & 109 & 109 & 0 & 0 & 0 & 0 & 54.8 & 429.8 \\
\AO{} & GPT-6.1-sol & 109 & 107 & 0 & 0 & 0 & 1 & 3.1 & 10.0 \\
\AO{} & DeepSeek-V4.1-Flash & 109 & 108 & 0 & 0 & 0 & 1 & 2.4 & 41.5 \\
\AO{} & GLM-5.3-Flash & 109 & 108 & 0 & 0 & 0 & 1 & 3.9 & 69.4 \\
\bottomrule
\end{tabular}
\end{table}

\section{Full \Ttwo{} Results and Exact Significance Tests}
\label{app:t2full}

\begin{table}[h]
\centering
\caption{Exact two-sided paired permutation $p$ values (10{,}000 permutations) for Table~\ref{tab:t2main}, with exact binary McNemar $p$ values in parentheses.}
\label{tab:t2pvals}
\small
\resizebox{\textwidth}{!}{%
\begin{tabular}{l r r r}
\toprule
Solver & \pred{} vs.\ \none{} ($\Delta$, $p$) & \gold{} vs.\ \none{} ($\Delta$, $p$) & \gold{} vs.\ \pred{} ($\Delta$, $p$) \\
\midrule
\Codex{} + GLM & $+3.0$ ($p = 0.1548$; McNemar $0.2800$) & $+13.2$ ($p = 0.0001$; McNemar $4.5 \times 10^{-7}$) & $+10.2$ ($p = 0.0001$; McNemar $1.9 \times 10^{-5}$) \\
\Codex{} + DeepSeek & $-0.3$ ($p = 0.9083$; McNemar $1.0000$) & $+10.6$ ($p = 0.0001$; McNemar $2.0 \times 10^{-6}$) & $+10.9$ ($p = 0.0001$; McNemar $1.2 \times 10^{-6}$) \\
\ClaudeCode{} + DeepSeek & $+2.2$ ($p = 0.2327$; McNemar $0.2962$) & $+10.3$ ($p = 0.0001$; McNemar $5.6 \times 10^{-6}$) & $+8.1$ ($p = 0.0001$; McNemar $1.1 \times 10^{-4}$) \\
\Codex{} + GPT-6.1-sol & $-2.4$ ($p = 0.1655$; McNemar $0.1360$) & $+8.2$ ($p = 0.0001$; McNemar $1.1 \times 10^{-5}$) & $+10.6$ ($p = 0.0001$; McNemar $2.0 \times 10^{-8}$) \\
\ClaudeCode{} + Claude Opus 5.5 & $+1.5$ ($p = 0.4041$; McNemar $0.4049$) & $+10.0$ ($p = 0.0001$; McNemar $4.7 \times 10^{-10}$) & $+8.5$ ($p = 0.0001$; McNemar $1.5 \times 10^{-8}$) \\
\bottomrule
\end{tabular}}
\end{table}

\begin{table}[h]
\centering
\caption{Full \Ttwo{} results across all 31 configurations under source-official metrics (311 questions per configuration).}
\label{tab:t2full}
\footnotesize
\setlength{\tabcolsep}{4.5pt}
\begin{tabular}{l l r r r r}
\toprule
Solver & Ontology condition & BI (EX) & FDA (EX) & Krama (0 to 1) & Overall \\
\midrule
\Codex{} + GLM & \none{} & 79.8 & 69.5 & 75.3 & 74.5 \\
 & \texttt{pred:auto\_ontology-glm} & 75.5 & 73.7 & 85.9 & 78.2 \\
 & \texttt{pred:ogda-glm} & 76.6 & 78.8 & 80.2 & 78.6 \\
 & \texttt{pred:tclaude-glm} & 72.3 & 75.4 & 82.2 & 76.7 \\
 & \texttt{pred:tcodex-glm} & 77.7 & 77.1 & 77.6 & 77.4 \\
 & \gold{} & 85.1 & 88.1 & 89.4 & 87.6 \\
\midrule
\Codex{} + DeepSeek & \none{} & 76.6 & 78.8 & 84.7 & 80.0 \\
 & \texttt{pred:auto\_ontology-deepseek} & 77.7 & 78.8 & 87.3 & 81.2 \\
 & \texttt{pred:ogda-deepseek} & 78.7 & 78.0 & 85.0 & 80.4 \\
 & \texttt{pred:tclaude-deepseek} & 73.4 & 83.1 & 84.7 & 80.7 \\
 & \texttt{pred:tcodex-deepseek} & 80.9 & 74.6 & 84.9 & 79.8 \\
 & \texttt{pred:tcodex-glm} & 80.9 & 84.7 & 86.3 & 84.1 \\
 & \texttt{pred:tcodex-gpt} & 79.8 & 80.5 & 84.8 & 81.6 \\
 & \gold{} & 86.2 & 90.7 & 94.9 & 90.7 \\
\midrule
\ClaudeCode{} + DeepSeek & \none{} & 74.5 & 74.6 & 85.6 & 78.1 \\
 & \texttt{pred:tclaude-claude} & 75.5 & 81.4 & 90.3 & 82.5 \\
 & \texttt{pred:tclaude-deepseek} & 73.4 & 77.1 & 90.6 & 80.3 \\
 & \texttt{pred:tclaude-glm} & 79.8 & 78.0 & 88.8 & 82.0 \\
 & \gold{} & 87.2 & 83.9 & 94.7 & 88.4 \\
\midrule
\Codex{} + GPT-6.1-sol & \none{} & 88.3 & 79.7 & 94.4 & 86.9 \\
 & \texttt{pred:auto\_ontology-gpt} & 86.2 & 85.6 & 89.6 & 87.0 \\
 & \texttt{pred:ogda-gpt} & 89.4 & 83.1 & 90.1 & 87.2 \\
 & \texttt{pred:tcodex-deepseek} & 81.9 & 80.5 & 92.8 & 84.9 \\
 & \texttt{pred:tcodex-glm} & 87.2 & 81.4 & 87.5 & 85.1 \\
 & \texttt{pred:tcodex-gpt} & 81.9 & 82.2 & 90.0 & 84.6 \\
 & \gold{} & 92.6 & 94.9 & 98.0 & 95.2 \\
\midrule
\ClaudeCode{} + Claude Opus 5.5 & \none{} & 86.2 & 81.4 & 93.0 & 86.5 \\
 & \texttt{pred:tclaude-claude} & 83.0 & 89.0 & 91.7 & 88.0 \\
 & \texttt{pred:tclaude-deepseek} & 82.8 & 85.6 & 93.1 & 87.0 \\
 & \texttt{pred:tclaude-glm} & 84.0 & 86.4 & 90.3 & 86.9 \\
 & \gold{} & 95.7 & 95.8 & 98.2 & 96.5 \\
\bottomrule
\end{tabular}
\end{table}

\clearpage
\section{Detailed \Tthree{} Breakdown}
\label{app:t3detail}

Table~\ref{tab:t3detail} reports per-judge subjective scores (DeepSeek-V4.1-Flash and GLM-5.3-Flash separately), seen versus proactively edited unseen unit counts, and per-source downstream accuracy deltas (BI-Bench, FDABench Lite, and KramaBench) for all nine \Tthree{} repair configurations.

\begin{table}[h]
\centering
\caption{Detailed \Tthree{} repair breakdown: modified seen/unseen unit counts (out of 50 seen / 44 unseen), per-judge subjective before/after scores (All 94 units), and per-source downstream $\Delta$ (pp) on Train (BI 43 / FDA 40 / KB 35) and combined Held-out (BI 51 / FDA 78 / KB 64).}
\label{tab:t3detail}
\footnotesize
\setlength{\tabcolsep}{3.2pt}
\resizebox{\textwidth}{!}{%
\begin{tabular}{l l r c c r r r r r r}
\toprule
 & & & \multicolumn{2}{c}{Subj.\ (Bef / Aft)} & \multicolumn{3}{c}{Train $\Delta$ (pp)} & \multicolumn{3}{c}{Held-out $\Delta$ (pp)} \\
\cmidrule(lr){4-5}\cmidrule(lr){6-8}\cmidrule(lr){9-11}
Repairer & Base & Seen/Unseen & DeepSeek & GLM & BI & FDA & KB & BI & FDA & KB \\
\midrule
CC + Claude & \texttt{self} & 16 / 10 & 0.658 / 0.669 & 0.709 / 0.719 & $+2.3$ & $-5.0$ & $+5.7$ & $+5.9$ & $-7.7$ & $-3.1$ \\
CC + DeepSeek & \texttt{self} & 23 / 18 & 0.600 / 0.601 & 0.651 / 0.654 & $+14.0$ & $+12.5$ & $-2.9$ & $+2.0$ & $+3.8$ & $-1.6$ \\
CC + GLM & \texttt{self} & 42 / 31 & 0.582 / 0.587 & 0.626 / 0.629 & $+2.3$ & $+12.5$ & $+5.7$ & $-5.9$ & $+2.6$ & $-3.1$ \\
\Codex{} + GPT & \texttt{self} & 24 / 22 & 0.658 / 0.664 & 0.712 / 0.717 & $+7.0$ & $+17.5$ & $+2.9$ & $+0.0$ & $+1.3$ & $+4.7$ \\
\Codex{} + DeepSeek & \texttt{self} & 24 / 8 & 0.567 / 0.568 & 0.621 / 0.624 & $+9.3$ & $+15.0$ & $+2.9$ & $-3.9$ & $+11.5$ & $-1.6$ \\
\Codex{} + GLM & \texttt{self} & 25 / 12 & 0.417 / 0.434 & 0.450 / 0.468 & $+0.0$ & $+2.5$ & $+5.7$ & $-2.0$ & $-3.8$ & $+3.1$ \\
\midrule
CC + Claude & CC + GLM & 32 / 30 & 0.582 / 0.595 & 0.626 / 0.637 & $+0.0$ & $+12.5$ & $+0.0$ & $-2.0$ & $-1.3$ & $-1.6$ \\
\Codex{} + GPT & CC + GLM & 38 / 30 & 0.582 / 0.586 & 0.626 / 0.631 & $+0.0$ & $+22.5$ & $+2.9$ & $+0.0$ & $-1.3$ & $-1.6$ \\
\Codex{} + DeepSeek & CC + GLM & 25 / 18 & 0.582 / 0.584 & 0.626 / 0.627 & $+4.7$ & $+15.0$ & $+5.7$ & $-2.0$ & $+0.0$ & $+0.0$ \\
\bottomrule
\end{tabular}}
\end{table}

\end{document}